\documentclass{article}
\PassOptionsToPackage{numbers, compress}{natbib}
\usepackage[preprint]{neurips_2025}

\usepackage[utf8]{inputenc} 
\usepackage[T1]{fontenc}    
\usepackage{hyperref}       
\usepackage{url}            
\usepackage{booktabs}       
\usepackage{amsfonts}       
\usepackage{amssymb}        
\usepackage{nicefrac}       
\usepackage{microtype}      
\usepackage{xcolor}         
\usepackage{graphicx}
\usepackage{amsmath}
\usepackage{multirow}
\usepackage{wrapfig}   
\usepackage{caption}   

\title{UAV-ON 2.0: Towards \\ Realistic Aerial Object-Goal Navigation}

\author{
	\textbf{
		Jianqiang Xiao\quad
		Haoxiang Shi\quad
		Guangyang Li} \\
	\textbf{
		Xu Chen\quad
		Xiang Deng\quad
		Liqiang Nie\thanks{Corresponding author}} \\
	Harbin Institute of Technology, Shenzhen \\
	\texttt{xiaojianqiang@hit.edu.cn}
}

\begin{document}

\maketitle

\begin{abstract}
Aerial object-goal navigation aims to enable unmanned aerial vehicles (UAVs) to autonomously locate semantically specified targets in large-scale outdoor environments. However, existing aerial ObjectNav benchmarks primarily focus on static targets in relatively open settings, while high-level point-to-point motion interfaces often abstract away the challenges of trajectory planning and flight execution. Consequently, these benchmarks provide limited assessment of active search under occlusion, adaptation to moving targets, and navigation under physical constraints. To address these limitations, we introduce UAV-ON 2.0, a benchmark that advances aerial ObjectNav along three complementary dimensions: occlusion-aware search, dynamic-target search, and execution-aware evaluation. UAV-ON 2.0 comprises 4,000 language-conditioned episodes spanning 20 map families and 35 scene instances, organized into three task settings---open-visible, occluded, and dynamic---with dedicated protocols for scene and object generalization. Beyond expanding the task settings, we establish a modular execution framework that connects high-level navigation decisions to local trajectory planning and flight execution, rather than relying solely on simulator-level point-to-point motion commands. Our evaluation protocol further accounts for time-varying target positions and distinguishes goal-region entry, collision-free goal-region entry, and successful task completion. Baseline evaluations reveal substantially lower success rates for semantic navigation agents in occluded and moving-target settings than in open-visible search, while exposing a pronounced gap between goal-region entry and successful task completion.
\end{abstract}

\vspace{0.5em}
\noindent\textbf{Keywords:} Object Goal Navigation; Aerial Embodied AI; Occluded-Target Search; Moving-Target Search; Benchmark

\section{Introduction}
\label{sec:intro}

\begin{figure}[t]
    \centering
    \includegraphics[width=\textwidth]{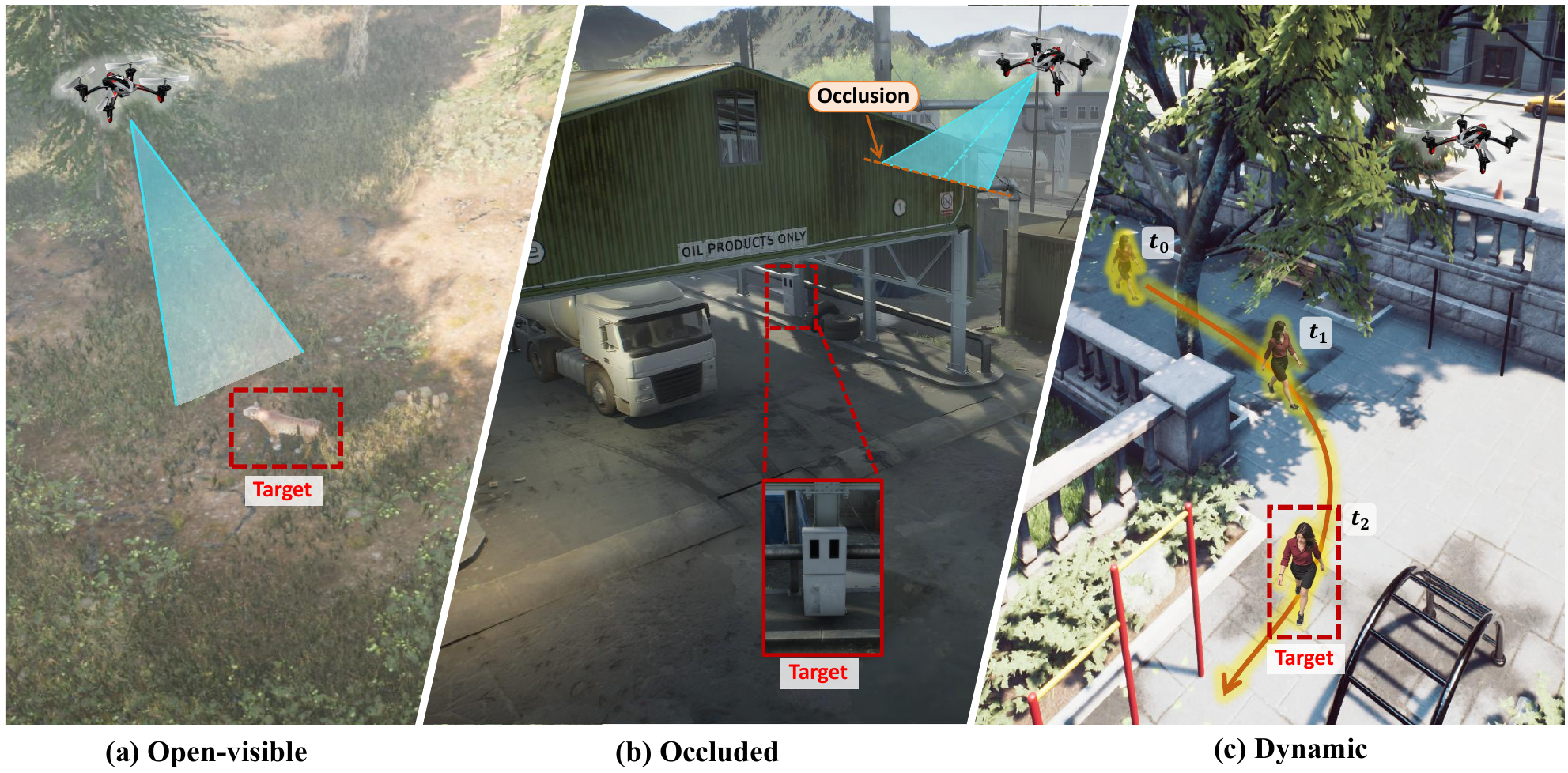}
    \caption{UAV-ON 2.0 extends aerial object-goal navigation to three search conditions: (a) T0 open-visible targets, (b) T1 occluded targets that require active viewpoint changes, and (c) T2 moving targets that require time-aware search.}
    \label{fig:teaser}
\end{figure}

A UAV searching for a language-described target must do more than recognize the target in an image. In real-world aerial search, targets may be hidden behind buildings or vegetation, requiring the UAV to actively seek informative viewpoints to improve target observability, a fundamental challenge in active vision~\cite{aloimonos,connolly}. Moving targets introduce additional challenges, as previously acquired observations may become outdated during the search. Even when a promising destination is identified, reaching it safely through obstacle-filled space remains difficult, motivating obstacle-aware trajectory planning for UAV flight~\cite{fastplanner,egoplanner}. Aerial object-goal navigation (ObjectNav) under these conditions therefore requires active information acquisition, adaptation to temporal change, and physically feasible flight execution.

Existing aerial ObjectNav benchmarks only partially assess these capabilities. UAV-ON~\cite{uavon} primarily focuses on static targets in relatively open settings, while occluded and moving targets have not been systematically organized into distinct evaluation conditions. On the execution side, aerial navigation benchmarks employ different action interfaces, ranging from predefined motion primitives~\cite{aerialvln,citynav,openfly} to continuous flight commands~\cite{openuav}. However, evaluations relying on predefined motion primitives or high-level simulator motion commands~\cite{aerialvln,citynav,openfly,uavon} may abstract away local obstacle avoidance and trajectory feasibility constraints that are central to autonomous UAV flight~\cite{fastplanner,egoplanner}. Consequently, they provide limited insight into how high-level navigation decisions translate into physically executed trajectories.

These limitations affect how benchmark results can be interpreted. Open-visible settings emphasize semantic localization and exploration coverage without explicitly testing an agent's ability to acquire informative viewpoints under occlusion. Static targets do not test adaptation to changing target locations. Similarly, high-level motion interfaces can obscure failures arising from local trajectory planning and physical execution. Consequently, conventional success metrics~\cite{anderson_eval} alone cannot distinguish whether an agent reaches the goal region, avoids collisions during execution, or successfully completes the task.

We introduce \textbf{UAV-ON 2.0}, a benchmark that extends aerial ObjectNav to occlusion-aware and dynamic-target search under a unified execution-aware evaluation protocol (Fig.~\ref{fig:teaser}). The benchmark comprises 4{,}000 language-conditioned episodes (2{,}000 for training and 2{,}000 for testing) across 20 map families and 35 scene instances, organized into three search conditions: open-visible (T0), occluded-target (T1), and moving-target (T2) search. Beyond these task settings, UAV-ON 2.0 provides a modular execution framework that connects high-level navigation decisions to local trajectory planning and flight execution through a standardized interface. All evaluated agents share the same execution configuration, enabling consistent assessment of navigation decisions under simulated flight dynamics. The evaluation further distinguishes goal-region entry (OSR), collision-free entry (Safe OSR), and successful completion (SR), with dynamic episodes evaluated against time-varying target positions.

Evaluations with four representative agents---a random navigation baseline, a CLIP-based heuristic navigation agent~\cite{clip}, and two frontier-based agents~\cite{yamauchi,fuel} guided by an open-vocabulary detector~\cite{groundingdino} and a VLM~\cite{qwen3vl}, respectively---reveal several important findings. Both frontier-based semantic agents exhibit substantial performance degradation in the newly introduced occluded and moving-target settings compared with open-visible search, highlighting the increased difficulty of these tasks. Moreover, gaps between goal-region entry and successful completion reveal that reaching a target region does not necessarily translate into successful task completion. Further analysis of collision and termination outcomes exposes distinct failure patterns across navigation agents.

Our contributions are threefold:
\begin{itemize}

\item \textbf{Challenging aerial ObjectNav benchmark.}
We establish a benchmark with three complementary search settings---open-visible, occluded, and moving-target search---comprising 4{,}000 language-conditioned episodes across 20 map families and 35 scene instances. The benchmark includes dedicated scene- and object-generalization protocols, supported by a systematic episode construction and validation pipeline.

\item \textbf{Unified execution-aware evaluation protocol.} We establish a modular evaluation interface that connects high-level navigation decisions to a shared local trajectory planner and simulated flight execution. The protocol standardizes waypoint constraints, collision and termination rules, and success evaluation against time-varying target positions, enabling consistent assessment through SR, OSR, Safe OSR, and SPL.

\item \textbf{Benchmark evaluation and diagnostic analysis.} We evaluate four representative agents on the same 2{,}000 test episodes. Paired episode-level comparisons reveal statistically supported performance differences, including a reversal in the relative SR and OSR rankings of the two frontier-based agents. Together with termination analyses, these results expose a substantial gap between goal-region entry and successful task completion.

\end{itemize}

\section{Related Work}
\label{sec:related}

\subsection{Aerial Object-Goal Navigation}
\label{sec:related_objectnav}

Object-goal navigation (ObjectNav) requires an agent to find a semantically specified target in an unknown environment. Ground-based approaches have explored goal-oriented semantic mapping and exploration~\cite{semexp,ans}, potential-based planning and unseen-target prediction~\cite{poni,peanut}, and learned navigation policies and visual representations~\cite{auxobjectnav,ego2map}. Zero-shot methods leverage vision--language models~\cite{zson,vlfm}, including language-driven navigation with hidden-object descriptions~\cite{cow}. Language-model-guided exploration uses semantic priors~\cite{lfg,esc,l3mvn}, topological reasoning~\cite{voronav}, and structured scene representations~\cite{sgnav,unigoal}; open-vocabulary 3D scene understanding offers complementary text-aligned spatial representations~\cite{openscene}.

Aerial ObjectNav shares the goal-search objective but introduces additional challenges arising from three-dimensional flight and viewpoint-dependent observability. Related 3D exploration frameworks, including TARE~\cite{tare} and FUEL~\cite{fuel}, address spatial exploration and motion planning. UAV-ON~\cite{uavon} established a large-scale benchmark for open-world aerial ObjectNav. Building on this setting, APEX~\cite{apex} introduces asynchronous hierarchical exploration with spatio-semantic mapping, while OctMem-Agent~\cite{octmem} employs adaptive octree memory to improve scene understanding and spatial exploration. These methods advance semantic reasoning, spatial memory, and target search in aerial environments. However, existing aerial ObjectNav evaluations primarily focus on static targets, leaving systematic assessment of occlusion-aware and moving-target search largely unexplored.

\subsection{Aerial Navigation Benchmarks}
\label{sec:related_benchmarks}

Embodied navigation benchmarks such as Habitat~\cite{habitat} established standardized evaluation protocols using metrics including SR and SPL~\cite{anderson_eval}, supported by large-scale 3D scene datasets~\cite{gibson,mp3d,hm3d}. Subsequent benchmarks expanded navigation toward multi-object navigation and memory~\cite{multion}, open-vocabulary object goals~\cite{hm3don}, and multi-modal lifelong navigation~\cite{goatbench}, while Habitat 2.0 and 3.0~\cite{habitat2,habitat3} introduced more interactive environments. Vision-and-language navigation has also been studied through route-instruction benchmarks~\cite{r2r,rxr} and continuous-environment evaluation~\cite{vlnce}. In the aerial domain, AerialVLN~\cite{aerialvln} established large-scale UAV vision-and-language navigation, with subsequent work extending aerial navigation to dialogue-based interaction~\cite{avdn,aerialvla}. CityNav~\cite{citynav} introduces real-world urban environments with geographically grounded navigation goals, while OpenFly~\cite{openfly} provides a large-scale platform for aerial vision-language navigation. OpenUAV~\cite{openuav} emphasizes realistic flight control and assistant-guided object search, and AeroVerse~\cite{aeroverse} provides a multi-task benchmark suite for aerospace embodied models. Although these efforts advance aerial navigation from different perspectives, their task definitions and evaluation protocols differ from autonomous semantic-goal search under explicit occlusion, target motion, and shared local planning constraints. UAV-ON 2.0 addresses these dimensions through dedicated search conditions, episode-level geometric and physical validity checks, and a unified planning-and-execution evaluation protocol (Table~\ref{tab:comparison}).

\begin{table}[t]
\centering
\small
\setlength{\tabcolsep}{3pt}
\begin{tabular}{@{}ccccc@{}}
\toprule
Benchmark & Task & Occl. & Mov. & Execution \\
\midrule
AerialVLN~\cite{aerialvln} & VLN & -- & -- & Discrete \\
OpenUAV~\cite{openuav} & Assisted & -- & -- & 6-DoF flight \\
CityNav~\cite{citynav} & VLN & -- & -- & Discrete \\
OpenFly~\cite{openfly} & VLN & -- & -- & Discrete \\
UAV-ON~\cite{uavon} & ObjectNav & -- & -- & Param. actions \\
\midrule
\textbf{UAV-ON 2.0 (ours)} & ObjectNav & \checkmark & \checkmark & \textbf{Wpt.+planner} \\\bottomrule
\end{tabular}
\caption{Comparison with aerial navigation benchmarks. Occl./Mov. indicate dedicated occluded- and moving-target settings. Execution denotes the representative evaluation interface.}
\label{tab:comparison}
\end{table}

\section{The UAV-ON 2.0 Benchmark}
\label{sec:benchmark}

\begin{figure}[t]
    \centering
    \includegraphics[width=\textwidth]{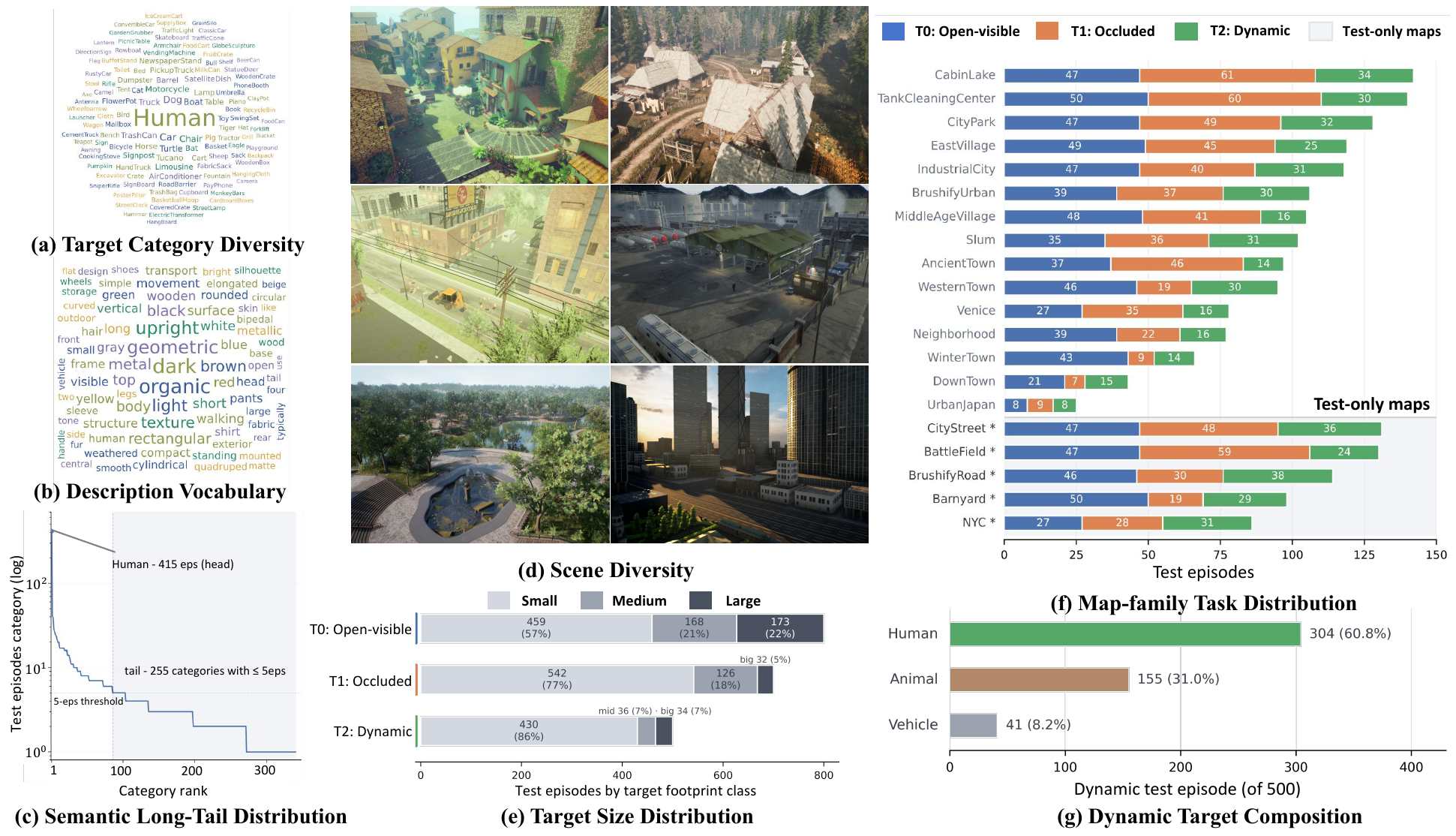}
\caption{Overview of the UAV-ON 2.0 test set. The test set contains 2,000 episodes across 20 map families. (a) Frequency-weighted word cloud of 340 target categories. (b) Vocabulary diversity from 852 distinct target descriptions. (c) Long-tailed distribution of target categories by episode frequency. (d) Representative simulated environments. (e) Target size distribution across the three search conditions, grouped by object footprint. (f) Episode distribution across map families, with five test-only families highlighted. (g) Composition of the 500 moving-target episodes across human, animal, and vehicle categories.}
    \label{fig:dataset}
\end{figure}

\subsection{Task Formulation}
\label{sec:task}

An episode is a partially observable, language-conditioned sequential decision problem. The agent receives a semantic goal specification consisting of the target's name, size, and natural-language description, together with the initial UAV state and a search budget of $H{=}150$ decision steps. At each decision step, the agent observes five RGB-D views (four horizontal cameras covering $360^\circ$ and one downward-facing camera) and its ego-state. It then outputs an ordered list of candidate waypoints, a stopping decision, and an optional viewpoint yaw. A shared execution framework (Sec.~\ref{sec:execution}) translates these navigation decisions into locally planned flight trajectories.

An episode terminates when the agent issues a stop command, the decision budget is exhausted, or the UAV collides with the environment. To bound the initial search scale, each episode initializes the target within an 80\,m horizontal radius of the UAV's starting position, without imposing a hard boundary on subsequent flight. Success requires a valid stop within $r_s=20\,\mathrm{m}$ of the target, evaluated against its current position for moving targets or any annotated reference point for extended targets, without collision.

The benchmark defines three search conditions (Fig.~\ref{fig:teaser}). \emph{Open-visible search} (T0) considers static targets that are visible from a wide range of viewpoints. \emph{Occluded-target search} (T1) introduces static targets hidden behind buildings or vegetation, requiring the agent to actively seek informative viewpoints to locate them~\cite{aloimonos,connolly}. \emph{Moving-target search} (T2) involves targets that patrol within the environment, requiring the agent to adapt its search as previously observed target positions become outdated. While T1 primarily challenges spatial observability, T2 introduces temporal changes in target location. These conditions represent distinct evaluation settings rather than a factorial separation of occlusion and motion.

Moving-target episodes are constructed using three fixed reference points that define a triangular patrol region. These points are used for episode construction and annotation, while the target moves along a patrol trajectory during navigation. UAV starting positions are sampled relative to the patrol region to provide a broad range of initial target distances, with all released episodes starting outside the success radius. Success is evaluated against the target's live position at the stopping decision (Sec.~\ref{sec:metrics}).

\subsection{Dataset Composition}
\label{sec:dataset}

\textbf{Scale and splits.} UAV-ON~2.0 comprises 4{,}000 episodes across 20 map families and 35 scene instances (15 training and 20 testing instances). Each split contains 800 open-visible, 700 occluded-target, and 500 moving-target episodes. The dataset covers 395 canonical target categories, including 340 in the test set (Fig.~\ref{fig:dataset}). The test set contains 852 distinct target descriptions, and 255 of its 340 categories appear in at most five episodes, reflecting a long-tailed semantic distribution (Fig.~\ref{fig:dataset}b,c). Target footprint distributions also vary across the three search conditions (Fig.~\ref{fig:dataset}e).

\textbf{Split semantics.} Training and test episodes are disjoint, with no shared start--goal pairs. All 15 training map families appear in the test set, alongside five test-only families.

\textbf{Generalization protocols.} The evaluation covers all 2{,}000 test episodes, including 559 (28\%) from five test-only map families (Barnyard, BattleField, BrushifyRoad, CityStreet, and NYC). Object generalization concerns unseen target assets rather than unseen semantic categories, with unseen-asset proportions of 50.4\%, 64.4\%, and 84.4\% for T0, T1, and T2, respectively.

\subsection{Episode Construction}
\label{sec:construction}

\begin{figure}[t]
    \centering
    \includegraphics[width=\textwidth]{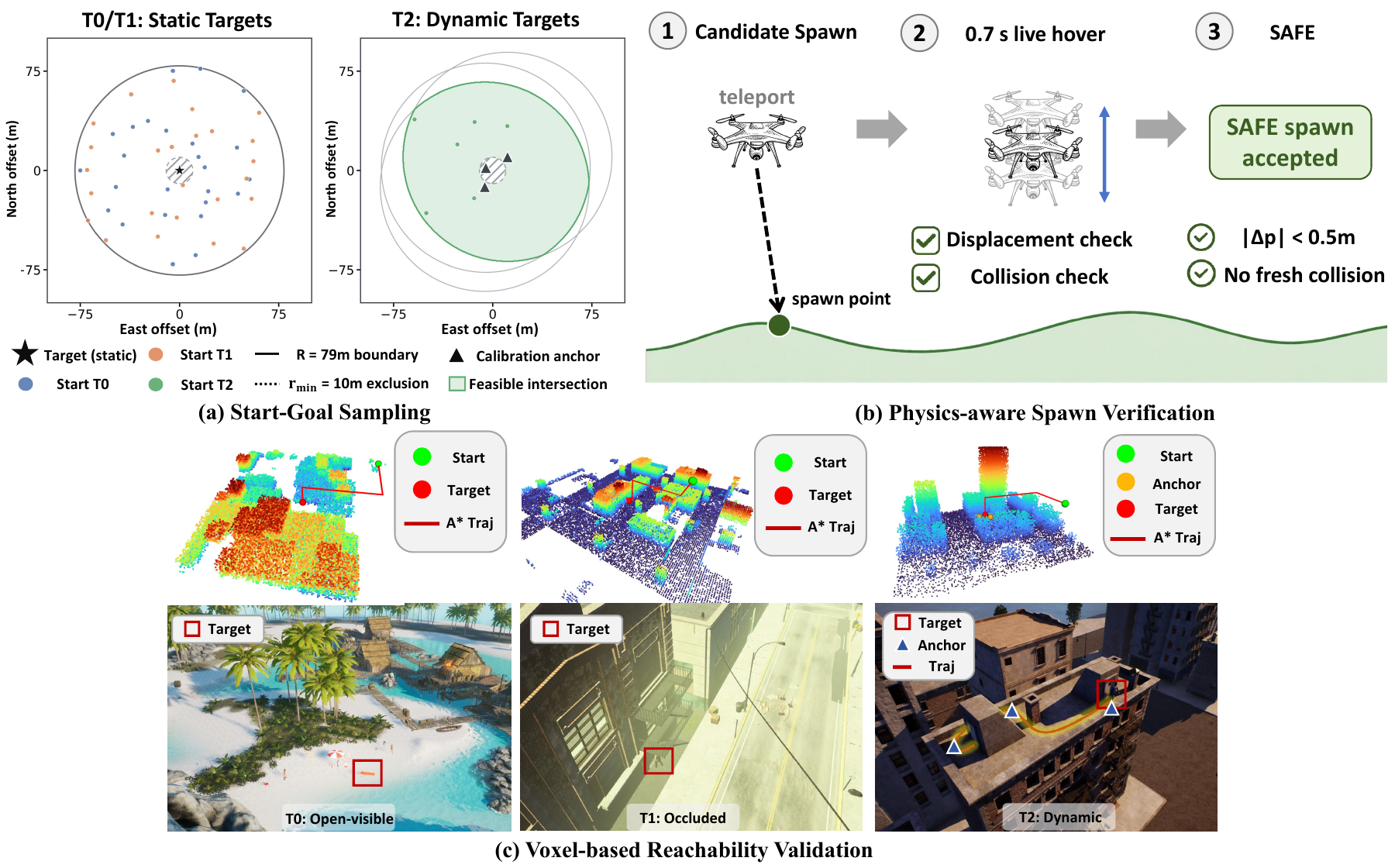}

\caption{Validated episode construction. (a) Start--goal sampling for the three search conditions, with terrain-aware altitude constraints. (b) Physics-aware spawn verification using an independent hover test with displacement and collision checks. (c) Voxel-based reachability validation using $A^\ast$ on a 1\,m occupancy grid. The resulting paths provide shortest-path references for evaluation rather than agent trajectories.}

\label{fig:construction}
\end{figure}

UAV-ON~2.0 constructs and validates episodes through a unified pipeline (Fig.~\ref{fig:construction}). For T0 and T1, candidate UAV starting positions are sampled from annular regions around static targets, subject to terrain-aware altitude constraints. For T2, starting positions are sampled from the feasible intersection of three discs centered on patrol reference points, rather than relative to the moving target's instantaneous position. Geometric reachability is then verified using $A^\ast$ search on a 1\,m occupancy grid, requiring a collision-aware path from each starting position to the corresponding goal region. Geometric reachability does not guarantee successful local execution. Physical spawn feasibility is checked through repeated in-simulator collision tests, while terrain consistency checks reject starting positions that violate ground-elevation constraints. Only candidates passing these validation stages are retained, with episode selection based on environment validity rather than agent performance. The resulting 2{,}000-episode test set is frozen for reproducible evaluation, with valid grid-based goal-region reference paths for all episodes. Independent post-construction audits further assess physical spawn stability and terrain consistency. Detailed construction criteria and validation results are provided in the supplementary material.

\section{Embodied Evaluation Protocol}
\label{sec:framework}

\subsection{Closed-Loop Execution}
\label{sec:execution}

\begin{figure}[t]
    \centering
    \includegraphics[width=\textwidth]{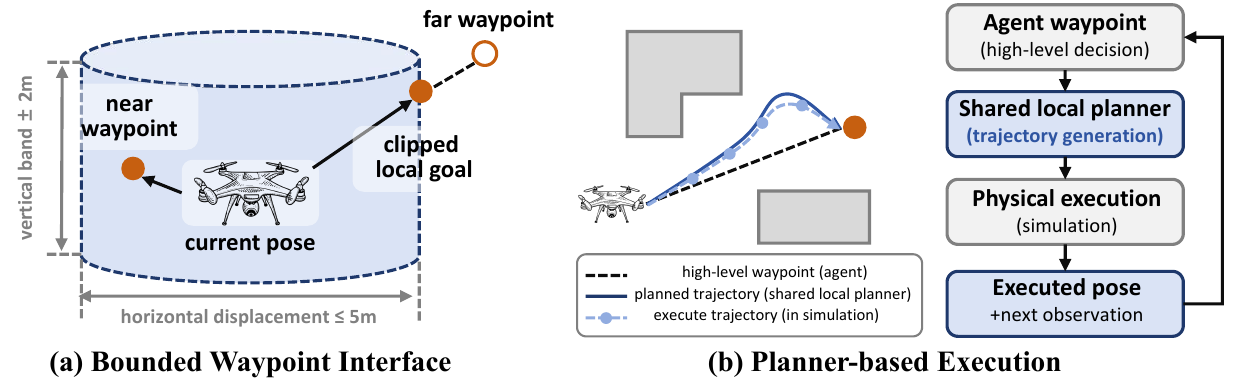}
    \caption{Shared planner-based embodied execution. (a) High-level waypoint commands are bounded to a $5$\,m horizontal displacement and a $\pm 2$\,m altitude band. (b) A shared local planning module generates obstacle-aware trajectories for execution under simulated flight dynamics.}
    \label{fig:framework}
\end{figure}

All agents operate under a shared closed-loop execution protocol (Fig.~\ref{fig:framework}). At each decision step, an agent receives RGB-D observations and ego-state information, and outputs candidate waypoints, an optional viewpoint yaw, and a stopping decision. The execution framework selects and bounds a candidate waypoint, generates a local trajectory, and executes it under simulated flight dynamics. Subsequent decisions are made using updated observations, allowing agents to adapt their navigation decisions based on the outcomes of previous actions.

Two components standardize the execution of high-level navigation decisions. \emph{Bounded waypoint interface} (Fig.~\ref{fig:framework}a): waypoint commands are restricted to a maximum horizontal displacement of $5$\,m and an altitude change within $\pm 2$\,m of the current UAV position. More distant waypoints are truncated to these limits, ensuring a consistent local action scale across agents. \emph{Planner-based execution} (Fig.~\ref{fig:framework}b): a shared local planning module converts the bounded waypoint into an obstacle-aware trajectory, which is executed under simulated flight dynamics~\cite{airsim}. Our implementation uses an EGO-Planner-style local planner~\cite{egoplanner}, while the modular interface separates high-level navigation decisions from the underlying trajectory planner. Specifically, the planner builds a local occupancy map from the five depth views and UAV ego-state, generates optimized B-spline trajectories, and tracks them through a 20\,Hz velocity-feedback controller. Thus, navigation performance is assessed through physically executed trajectories rather than idealized point-to-point motion commands.

The execution interface supports both waypoint-level and asynchronous decision making. In the default mode, agents make navigation decisions upon receiving observations at decision points. The asynchronous mode allows agents to receive streaming observations and issue new waypoint or stop commands during flight. New waypoint commands can supersede the current waypoint before the ongoing flight leg is completed, while stop requests initiate braking under simulated flight dynamics. Both modes preserve the same waypoint bounds. All four evaluated agents use the default waypoint-level mode with a 150-step decision budget. A proposed distance-budgeted continuous-execution profile for high-frequency navigation policies is outlined in the supplementary material.

To ensure fair comparisons, all four evaluated agents operate under identical waypoint constraints, sensor configurations, collision rules, and a $150$-step decision budget. Under the evaluation protocol, agents are restricted to permitted observations and ego-state information; direct simulator control and access to privileged ground-truth information, including moving-target poses, are prohibited. All four agents use the same local planning backend, ensuring consistent execution conditions. Consequently, the reported performance differences are measured under a common executor rather than across different trajectory planning implementations.

\begin{table}[t]
\centering
\setlength{\tabcolsep}{3.4pt}
\resizebox{\textwidth}{!}{
\begin{tabular}{@{}l*{16}{c}@{}}
\toprule
\multirow{2}{*}{Agent} & \multicolumn{4}{c}{SR (\%) $\uparrow$} & \multicolumn{4}{c}{OSR (\%) $\uparrow$} & \multicolumn{4}{c}{Safe OSR (\%) $\uparrow$} & \multicolumn{4}{c}{SPL (\%) $\uparrow$} \\
\cmidrule(lr){2-5}\cmidrule(lr){6-9}\cmidrule(lr){10-13}\cmidrule(l){14-17}
& T0 & T1 & T2 & All & T0 & T1 & T2 & All & T0 & T1 & T2 & All & T0 & T1 & T2 & All \\
\midrule
Blind Random & 3.00 & 1.71 & 1.60 & 2.20 & 8.50 & 7.86 & 11.80 & 9.10 & 7.25 & 6.86 & 11.20 & 8.10 & 0.39 & 0.17 & 0.27 & 0.28 \\
CLIP-H & 0.50 & 0.14 & 0.80 & 0.45 & 4.38 & 3.86 & 4.00 & 4.10 & 4.38 & 3.86 & 4.00 & 4.10 & 0.09 & 0.11 & 0.14 & 0.11 \\
GDN-Frontier & \textbf{6.50} & \textbf{3.14} & \textbf{4.00} & \textbf{4.70} & 12.12 & 10.00 & 16.80 & 12.55 & 11.88 & 9.43 & 16.40 & 12.15 & 3.16 & \textbf{1.78} & \textbf{1.99} & \textbf{2.39} \\
Qwen-Frontier & \textbf{6.50} & 1.14 & 1.00 & 3.25 & \textbf{18.25} & \textbf{14.57} & \textbf{22.20} & \textbf{17.95} & \textbf{17.38} & \textbf{13.57} & \textbf{21.60} & \textbf{17.10} & \textbf{3.27} & 0.46 & 0.19 & 1.52 \\
\bottomrule
\end{tabular}
}

\caption{Performance of four representative agents on the UAV-ON 2.0 test set (2,000 episodes). T0, T1, and T2 contain 800 open-visible, 700 occluded-target, and 500 moving-target episodes, respectively. The ``All'' columns report performance over the complete test set. SR denotes Success Rate, OSR Oracle Success Rate, Safe OSR collision-free OSR, and SPL Success-weighted Path Length. All agents are evaluated on identical episodes without exclusions. Bold indicates the best result in each column, including ties.}

\label{tab:main}

\end{table}

\subsection{Evaluation Metrics}
\label{sec:metrics}

\textbf{Evaluation measures.} We report SR, OSR, Safe OSR, and SPL to evaluate different aspects of navigation performance. \emph{Success Rate (SR)} measures successful task completion, requiring a valid stop within the success radius $r_s=20\,\mathrm{m}$ without environmental collision. For moving targets, success is determined using the target's live position at the stopping decision. \emph{Oracle Success Rate (OSR)} records whether the UAV ever enters the goal region along its executed trajectory, regardless of subsequent collision or termination. It measures spatial entry rather than visual target recognition. \emph{Safe OSR} additionally requires the absence of environmental collisions throughout the episode. By definition, $\mathrm{SR}\leq\mathrm{SafeOSR}\leq\mathrm{OSR}$. \emph{Success-weighted Path Length (SPL)} measures path efficiency conditioned on success.

\textbf{Collision and validity rules.} Environmental collisions are treated as navigation failures and remain in the evaluation denominator. They invalidate SR, Safe OSR, and SPL, while OSR preserves any recorded goal-region entry. Infrastructure faults and method-process errors are logged separately, with any exclusions documented alongside the corresponding evaluation denominators.

\textbf{Dense oracle.} Goal-region entry is evaluated by a benchmark-side oracle that samples UAV-to-target distances at $10$\,Hz in simulation time, independently of the agent's observation and decision frequency. The terminal position is also explicitly checked. For moving targets, distances are computed against the live actor pose rather than a static reference. The oracle is inaccessible to navigation agents and applies uniformly across evaluation profiles.

\textbf{Goal-region reference and SPL.} SPL uses a shortest-path reference computed on a $1$\,m occupancy grid with 6-connectivity and $1$\,m obstacle dilation. The reference distance is the shortest path from the starting position to any reachable free cell within the goal region, consistent with the success radius. For moving targets, the reference goal region is fixed around the patrol centroid, whereas success is evaluated against the live target position. Dynamic SPL therefore provides a proxy measure of path efficiency under a static spatial reference, rather than the efficiency of an optimal interception trajectory.

\subsection{Representative Agents}
\label{sec:baselines}

We evaluate four representative agents covering different approaches to aerial object-goal navigation. \textbf{Blind Random} selects waypoints without using goal semantics, serving as a non-semantic reference. \textbf{CLIP-H} employs CLIP~\cite{clip} to score candidate waypoints through visual--language similarity, providing a lightweight navigation heuristic without explicit mapping. \textbf{GDN-Frontier} combines GroundingDINO~\cite{groundingdino} for open-vocabulary object detection with FUEL-style 3D frontier exploration~\cite{fuel}, coupling semantic target detection with spatial exploration. \textbf{Qwen-Frontier} uses Qwen3-VL~\cite{qwen3vl} to evaluate visual observations against the target description and guide frontier selection through an image--text matching value map.

These agents represent non-semantic exploration, map-free visual--language navigation, detector-guided frontier exploration, and VLM-guided frontier exploration, respectively. GDN-Frontier and Qwen-Frontier share the same frontier exploration scaffold but differ in both their perception and stopping mechanisms; their comparison therefore does not constitute a single-variable ablation. All four agents are evaluated without training or fine-tuning on UAV-ON~2.0, with T0, T1, and T2 serving as evaluation conditions rather than separately trained tasks. Detailed implementations and configurations are provided in the supplementary material.

\section{Benchmark Evaluation}
\label{sec:experiments}

\subsection{Baseline Performance}
\label{sec:mainresults}

We evaluate four representative agents on the same 2,000 test episodes under a unified execution and evaluation protocol. Table~\ref{tab:main} summarizes their performance in terms of SR, OSR, Safe OSR, and SPL.

GDN-Frontier achieves the highest overall SR (4.70\%), whereas Qwen-Frontier achieves the highest OSR (17.95\%) despite a lower SR (3.25\%). Paired episode-level comparisons support both GDN-Frontier's SR advantage over Qwen-Frontier (Holm-adjusted $p=0.0253$) and Qwen-Frontier's OSR advantage ($p<0.001$). This ranking reversal highlights the complementary information captured by goal-region entry and successful task completion. Full statistical results are provided in the supplementary material.

Across the predefined generalization splits, neither frontier-based agent shows a consistent SR decrease on test-only map families, whereas both attain lower SR on unseen target assets. Because these agents are not trained on UAV-ON~2.0 and the subsets differ in composition, these results describe performance across benchmark splits rather than isolated generalization effects (see the supplementary material).

\subsection{Search-Condition Analysis}
\label{sec:conditions}

The results reveal substantial performance differences across search conditions, particularly for frontier-based semantic agents. Qwen-Frontier's SR decreases from 6.50\% in open-visible search (T0) to 1.14\% under occlusion (T1) and 1.00\% with moving targets (T2), while GDN-Frontier declines from 6.50\% to 3.14\% and 4.00\%, respectively. These results indicate that performance on open-visible targets does not necessarily transfer to more challenging search conditions. However, the three conditions are not controlled interventions: scene composition and target characteristics vary across tasks, and moving targets may also be occluded. We therefore interpret these differences as observed performance contrasts rather than isolated causal effects of occlusion or target motion.

Dynamic-target evaluation reveals a further distinction between goal-region entry and successful task completion. Despite lower SR in T2 than T0, GDN-Frontier's OSR increases from 12.12\% to 16.80\%, and Qwen-Frontier's from 18.25\% to 22.20\%. Blind Random exhibits a similar pattern, with OSR increasing from 8.50\% to 11.80\% while SR remains low. Because both the UAV and target can move, goal-region entry reflects their relative proximity and does not necessarily indicate effective target pursuit or recognition.

\subsection{Entry-to-Completion Gap}
\label{sec:failures}

\begin{figure}[t]
    \centering
    \includegraphics[width=0.75\textwidth]{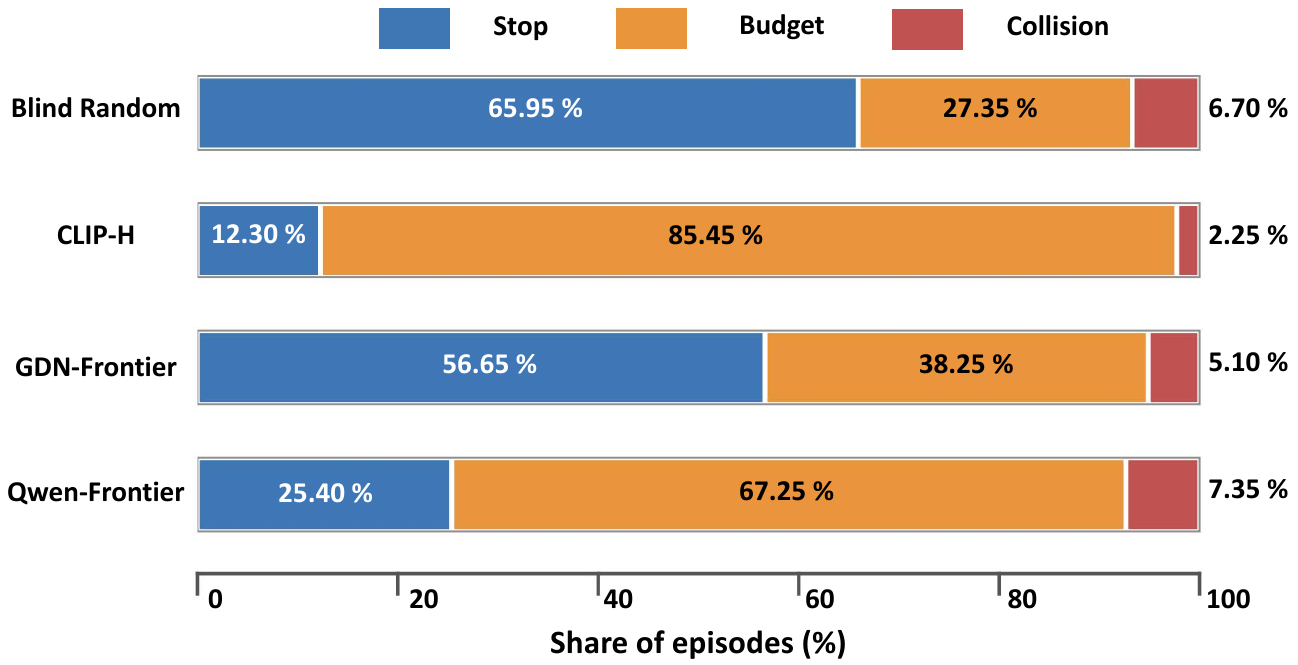}
    \caption{Termination outcomes of four representative agents on the UAV-ON~2.0 test set (2,000 episodes). Each bar shows the proportion of episodes ending through stopping, decision-budget exhaustion, or environmental collision.}
    \label{fig:termination}
\end{figure}

Fig.~\ref{fig:termination} shows distinct termination patterns across agents. CLIP-H and Qwen-Frontier predominantly exhaust their decision budgets (85\% and 67\%), whereas Blind Random and GDN-Frontier more frequently terminate through stop events (66\% and 57\%). Environmental collisions account for at most 8\% of episodes across all four agents. These distributions characterize how episodes end, but do not directly identify whether failures arise from perception, planning, or stopping decisions.

The gap between goal-region entry and task completion is more pronounced than the loss associated with collisions. As shown in Table~\ref{tab:main}, the difference between Safe OSR and SR ranges from 3.7 to 13.9 percentage points across the four agents, whereas the difference between OSR and Safe OSR is at most 1.0 percentage point. This contrast is particularly evident for Qwen-Frontier (13.9 versus 0.9 percentage points) and GDN-Frontier (7.5 versus 0.4 percentage points). These results indicate that agents frequently enter the goal region without collision but fail to complete the task successfully. Importantly, this entry-to-completion gap does not necessarily reflect stopping errors alone. Agents may enter the region without recognizing the target, stop outside the success radius, exhaust their decision budgets, or lose proximity to a moving target.

For the two frontier-based semantic agents, the entry-to-completion gap is substantially larger in moving-target search. For Qwen-Frontier, the Safe OSR--SR gap increases from 10.88 percentage points in T0 to 20.60 in T2, while GDN-Frontier exhibits a corresponding increase from 5.38 to 12.40 points. Unlike static-target navigation, successful termination in T2 depends on the target's live position at the stopping decision, so transient proximity does not necessarily translate into a successful stop. Although the task conditions also differ in scene and target characteristics, these results highlight the importance of distinguishing spatial goal-region entry from successful task completion when evaluating dynamic-target navigation. We further examine the agents' stopping signals in Sec.~\ref{sec:stopping}.

\subsection{Stopping Diagnostics}
\label{sec:stopping}

To better understand these outcomes, we examine the stopping signals used by the four agents. Blind Random employs a fixed-probability stopping rule, while the three semantic agents rely on different visual signals. GDN-Frontier requires high detector confidence to trigger target-based stopping, but such detections are infrequent in the tested environments. Qwen-Frontier's image--text matching scores remain low for small targets, making reliable stopping difficult. For CLIP-H, near-goal and distant observations yield nearly identical median similarity scores (0.199 versus 0.197 across 591 calibration samples), indicating limited distance discrimination in the tested configuration. These findings suggest that threshold adjustment alone may be insufficient to achieve reliable stopping, although unsuccessful episodes may also involve exploration and perception failures.

\section{Discussion and Conclusion}
\label{sec:conclusion}

\paragraph{What UAV-ON~2.0 reveals.} Under a shared execution protocol, the two frontier-based agents exhibit lower SR under occluded and moving-target conditions than in open-visible search. The substantial gap between Safe OSR and SR further shows that collision-free goal-region entry does not necessarily yield successful task completion. Despite the low absolute SR of current baselines, paired comparisons reveal statistically supported differences in navigation performance. These results establish discriminative reference points rather than an upper bound on achievable benchmark performance.

\paragraph{Limitations.} UAV-ON~2.0 remains simulation-based and does not establish real-world transfer. Moving targets follow scripted patrol motions, and the three search conditions do not independently isolate the effects of occlusion and motion. Training and test sets partially share map families, limiting unseen-scene generalization claims to the five test-only families. Dynamic SPL relies on a fixed spatial reference rather than an optimal interception trajectory. Since all evaluated agents share a single local planning backend, the sensitivity of evaluation outcomes to alternative planners remains unexamined. Future work will examine real-world transfer and evaluation under alternative local planners.

\paragraph{Conclusion.} UAV-ON~2.0 provides a benchmark for studying aerial object search under challenging visibility, target motion, and simulated flight execution, with a unified execution-aware evaluation protocol. It serves as a common testbed for developing and evaluating aerial navigation methods across these challenges.

{
    \small
    \bibliographystyle{plainnat}
    \bibliography{main}
}

\newpage

\appendix
\begin{center}
    {\LARGE\bfseries Supplementary Material}
\end{center}
\vspace{0.4em}

\begin{center}
    \includegraphics[width=\textwidth]{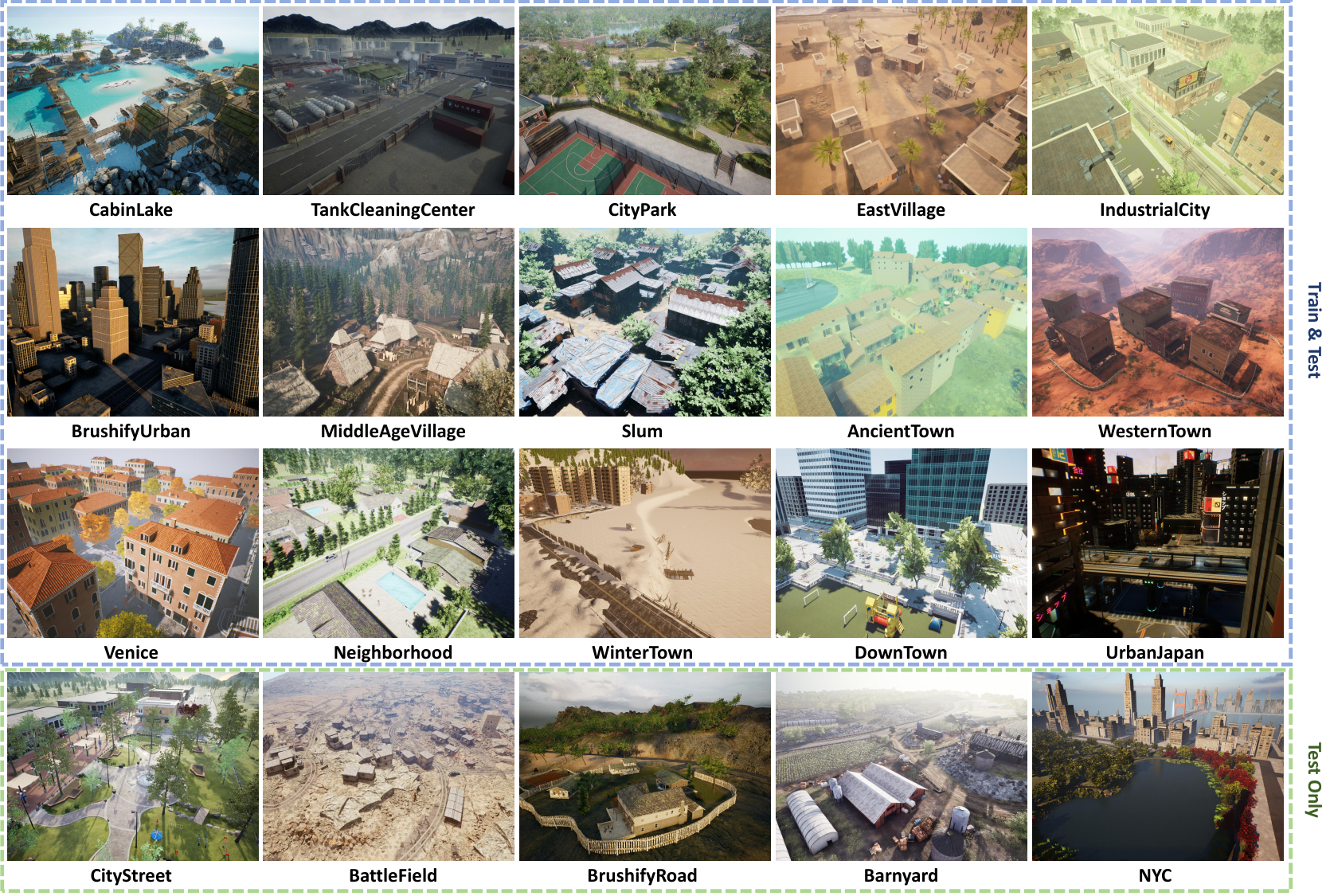}
    \captionof{figure}{The 20 unique map families in UAV-ON 2.0, one aerial view each. Environments span dense urban cores, waterfronts and canals, snowfields, farmland and rangeland, industrial plants, and residential blocks; the 35 independently packaged instances are built from these families (Sec.~\ref{suppl:construction}).}
    \label{suppl:scenes}
\end{center}
\vspace{0.3em}

\noindent This appendix provides additional details and analyses supporting the main paper. Section~\ref{suppl:construction} describes dataset construction, episode sampling, and quality validation. Section~\ref{suppl:protocol} details the evaluation metrics, shared planner, execution profiles, and fairness rules. Section~\ref{suppl:agents} presents the four reference agents and their implementation details, while Sec.~\ref{suppl:platform} reports platform configurations and diagnostic experiments. Section~\ref{suppl:results} provides extended results, including paired statistical comparisons, exploration-range analysis, lightweight evaluation subsets, and generalization studies. Finally, Sec.~\ref{suppl:repro} summarizes reproducibility and release information. We include the four evaluated agents as reference points for task difficulty rather than as state-of-the-art attempts: all four are zero-shot, share a frozen execution stack, and involve no benchmark-specific training, so the observed success rates primarily reflect the difficulty of the task suite and leave substantial room for future methods. All baseline performance statistics derive from the frozen $2{,}000$-episode test split.

\section{Dataset Construction Details}
\label{suppl:construction}

\subsection{Scene Assets and Target Examples}
\begin{figure}[t]
    \centering
    \includegraphics[width=0.5\textwidth]{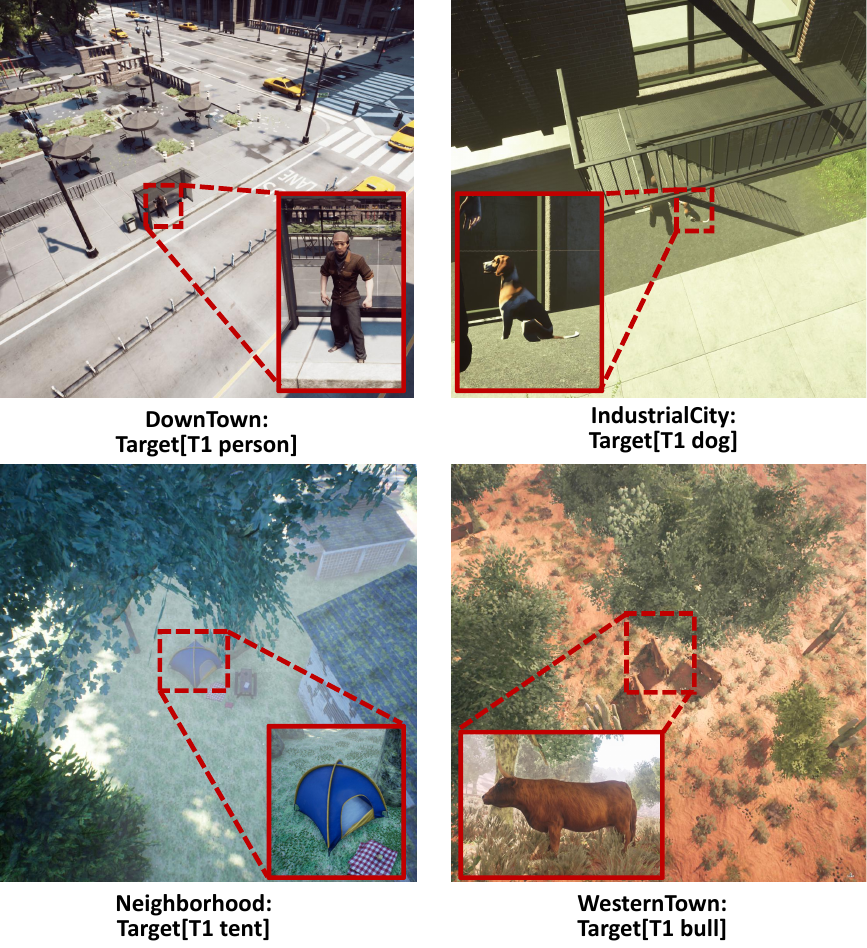}
    \caption{Representative occluded-target (T1) examples. Targets are situated near occluding structures, such as buildings, vegetation, and surrounding objects, resulting in viewpoint-dependent visibility. Red boxes and zoomed insets highlight the targets in four environments: DownTown (person), IndustrialCity (dog), Neighborhood (tent), and WesternTown (bull).}
    \label{suppl:occlusion}
\end{figure}
\begin{figure}[t]
    \centering
    \includegraphics[width=\textwidth]{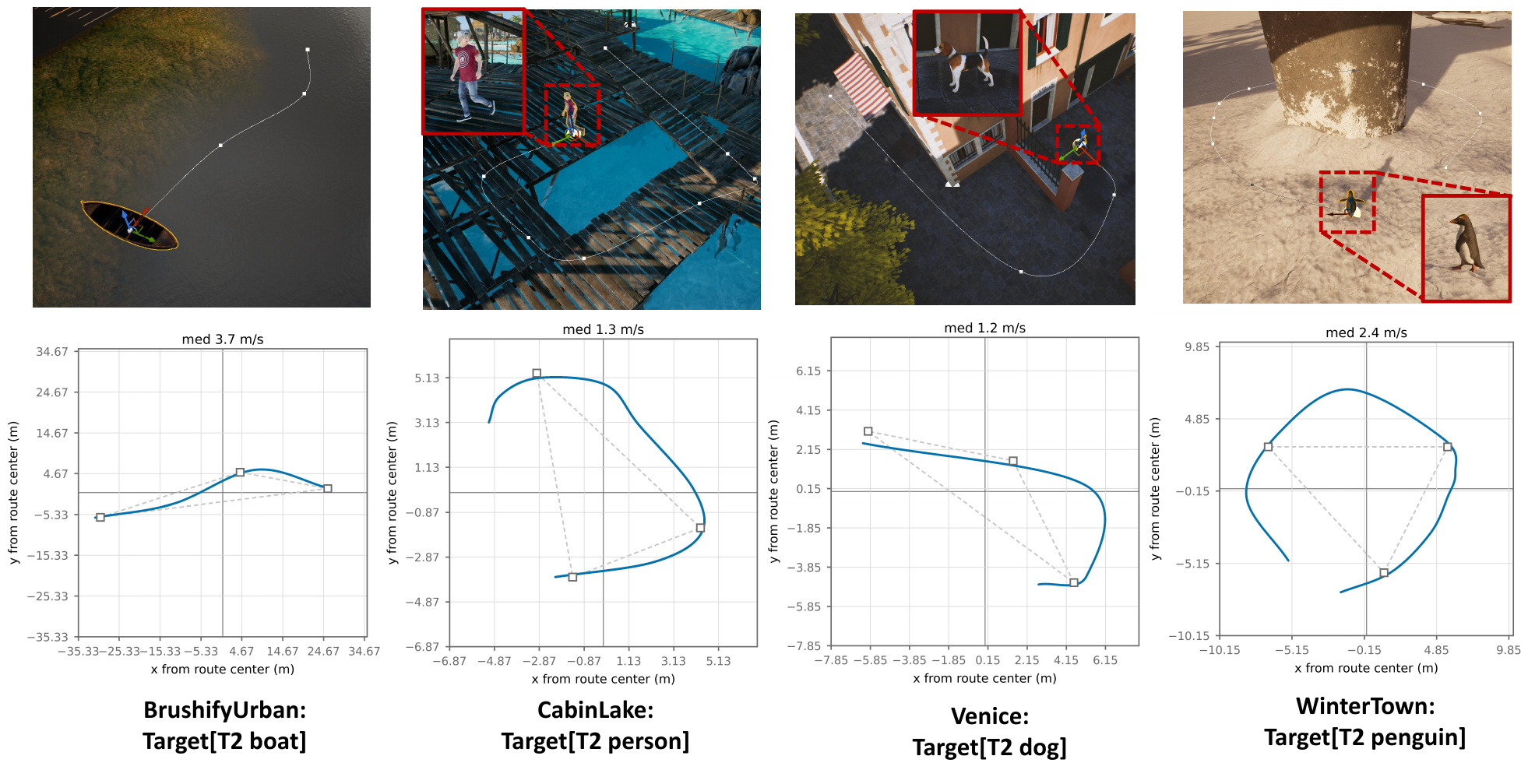}
    \caption{Representative dynamic (T2) targets and their patrol routes. For each example the aerial view (red box, zoom inset) locates the actor in its scene; the panel beside it shows the measured patrol trajectory over 120\,s at 10\,Hz (blue path; open squares = the three route markers, dashed = their triangle; axes centered on the route centroid). Shown: BrushifyUrban boat (median 3.7\,m/s), CabinLake person (1.3\,m/s), Venice dog (1.2\,m/s), WinterTown penguin (2.4\,m/s).}
    \label{suppl:actors}
\end{figure}
The benchmark builds on \textbf{35 independently packaged scene instances} of \textbf{20 unique map families}. Each instance is a packaged Unreal Engine build flown through AirSim, with per-instance sensor rigs and camera field of view read from the live simulator at runtime (Sec.~\ref{suppl:engineering}); the families span dense urban cores, waterfronts and canals, snowfields, farmland and rangeland, industrial plants, and residential blocks (Fig.~\ref{suppl:scenes}).

Occluded-target (T1) instances are situated near structural occluders, including buildings, vegetation, and surrounding objects. Such geometry makes target visibility dependent on the unmanned aerial vehicle's (UAV) observation viewpoint. Fig.~\ref{suppl:occlusion} illustrates representative target placements and their surrounding structures.

Moving targets (T2) follow scripted patrol motions defined by three reference markers. The markers specify the patrol region, while executed trajectories may follow curved paths rather than the marker triangle's edges. Fig.~\ref{suppl:actors} visualizes representative target motions recorded at 10\,Hz over 120\,s, illustrating variations in trajectory geometry and target speed.

\subsection{Episode Sampling}
Static (T0/T1) spawn candidates are drawn by uniform-areal disk sampling of radius 79\,m around the goal ($r = 79\sqrt{u}$\,m for $u\!\sim\!\mathcal{U}[0,1)$), satisfying the benchmark's horizontal search-range constraint of $r<80$\,m. The disk draw is combined with a minimum-distance rejection check --- at least 10\,m horizontal distance to the goal --- and a nominal 20\,m altitude offset above the goal plane. Final birth heights are set by a terrain-aware above-ground-level (AGL) gate --- height over the local terrain rather than world-$z$ --- described below. The radius bound applies horizontally, so straight-line start--goal distances in the released split reach 81.5\,m (67 of 2{,}000 episodes exceed 79\,m).

Dynamic (T2) starting positions are sampled within the bounding box of the three patrol markers using rejection sampling. A candidate is accepted only if it lies within all three 79\,m-radius discs centered on the markers and maintains a horizontal distance of at least 10\,m from the static patrol anchor. Sampling allows up to 200 attempts, with the same nominal altitude offset as in T0/T1.

\subsection{Episode Validation and Quality Control}
\textbf{Geometric reachability.} Reference connectivity is validated using A$^*$ search on a 1\,m-resolution, 6-connected occupancy grid with obstacle dilation. Each retained episode must have a collision-aware reference path from its starting position to the goal region. All 2{,}000 test episodes have valid goal-region reference paths in the frozen registry (Sec.~\ref{suppl:protocol}). Geometric connectivity, however, does not guarantee successful execution by an online local planner.

\textbf{Physical spawn and terrain checks.} Spawn feasibility is evaluated using simulator-based collision, stability, and terrain-consistency checks. Additional live-hover tests are applied selectively rather than to every released spawn. Among 820 tested stations, 794 satisfied the 0.7\,s hover criterion ($|\Delta p|<0.5$\,m without new collision), 9 were rejected after physical ejection, and 17 were inconclusive and re-tested. Ground elevation is measured per scene by downward-depth sampling on a 5\,m grid, smoothed with a conservative windowed maximum, and serves as the terrain reference for both the AGL gate and the below-ground audits (no violations across 7{,}417 probes). Among 198 ambiguous candidates, 170 were cleared, 22 rejected, and 6 discarded as inconclusive. These construction-time checks determine candidate admission, with detailed implementation procedures provided in Sec.~\ref{suppl:platform}.

\begin{wraptable}{r}{0.58\textwidth}
\centering
\small
\setlength{\tabcolsep}{3pt}
\begin{tabular}{@{}p{2.05cm}p{2.6cm}p{2.5cm}@{}}
\toprule
Validation check & Criterion / method & Audited outcome \\
\midrule
Geometric reachability & 1\,m grid, 6-connected A$^*$ & 2{,}000/2{,}000 valid paths \\
Hover stability & 0.7\,s hover, $|\Delta p|<0.5$\,m & 794 passed / 820 stations \\
Terrain consistency & Ground-elevation probes & 0 violations / 7{,}417 probes \\
Ambiguous spawn verification & Additional surface checks & 170 passed, 22 rejected, 6 dropped \\
\bottomrule
\end{tabular}
\caption{\textbf{Dataset validation summary.} All 2{,}000 test episodes have valid geometric reference paths. Hover checks cover 820 sampled stations, of which 794 passed, 9 were rejected after physical ejection, and 17 were inconclusive and re-tested. Terrain and ambiguous-spawn results refer to separate construction-time checks, not additional episode counts.}
\label{suppl:validationsummary}
\end{wraptable}
\textbf{Seven-gate quality filtering.} The 5{,}195-episode candidate pool was filtered to 2{,}000 by seven construction-time validation stages: start--geodesic pairing; a reachability band ($15\,\mathrm{m} < $ construction-time path to the goal column $< 180$\,m --- distinct from the goal-region reference used for SPL, which reaches any free cell within the 20\,m success region and hence yields shorter paths) with \textbf{AGL\,$\geq$\,10\,m} birth height; spawn and path occupancy screens; zero offline audit flags; live-physics verdicts (spawns over unmeasured terrain require a live-probe SAFE verdict); and live adjudication of candidates whose offline occupancy evidence was ambiguous (the 198-candidate surface-probe audit above). Selection uses environment-validity signals only --- \emph{never} per-method success rates. Table~\ref{suppl:validationsummary} summarizes the audited outcomes.

\subsection{Dataset Finalization and Statistics}
Invalid or missing episodes are replaced while preserving their episode IDs, and the final release and goal-region reference registry are frozen for evaluation. Both training and test splits follow the same episode-sampling and geometric-validity procedures. All 2{,}000 episodes in each split have valid goal-region reference paths, including geometric re-verification of the training split at freezing. The additional live-hover validation campaign described above was conducted for selected test-split candidates, but not for the training split.

Beyond the statistics reported in the main paper, the test split contains 1{,}390 annotated target instances, of which 898 are referenced by at least one released episode. Goal-region reference-path lengths range from 4 to 98\,m (quartiles: 34/53/71\,m). Moving targets (T2) have speeds of 0.65--3.7\,m/s and patrol-route scales of 10--60\,m. Table~\ref{suppl:scenesubsets} provides per-scene and per-condition episode counts for the frozen test split and its subsets.

\section{Evaluation Protocol Formal Semantics}
\label{suppl:protocol}

\subsection{Termination and Metric Semantics}
\textbf{SR} requires an agent-initiated stop whose final distance to the target is $\le r_s = 20$\,m --- evaluated against the live target position for moving targets --- without environmental collision. \textbf{OSR} records whether the UAV entered the goal region at any point during the episode, regardless of subsequent collision. \textbf{Safe OSR} additionally requires the episode to be collision-free. Collision immediately terminates an episode, yielding zero SR, Safe OSR, and SPL, while OSR preserves any prior goal-region entry; missed stops and budget exhaustion are failures whose entry outcome follows the OSR definition. Success is evaluated at the vehicle's rest position after the stop command completes (including braking), not at the instant the command is issued.
The 79\,m radius constrains only initial spawn sampling (Sec.~\ref{suppl:construction}); UAV flight is not subject to a corresponding spatial boundary, and agents empirically range well beyond it (Sec.~\ref{suppl:pairedanalysis}). Infrastructure failures, such as simulator errors or failed environment initialization, are handled separately from navigation outcomes and trigger episode retries rather than being counted as navigation failures.

\subsection{Goal-Region Reference and SPL}
The reference path is computed as the shortest 6-connected path on a 1\,m-resolution occupancy grid with 1\,m obstacle dilation, from the starting position to any reachable free cell within 20\,m of the target, matching the spatial threshold used in the success criterion. All 2{,}000 test episodes have valid goal-region reference paths in the frozen registry. SPL is computed as $\mathrm{SPL}_i=S_i\ell_i/\max(p_i,\ell_i)$, where $S_i$ indicates navigation success, $\ell_i$ is the reference path length, and $p_i$ is the actual traveled distance; unsuccessful episodes receive zero SPL. For moving targets (T2), the reference is computed to a fixed goal region around the patrol centroid, whereas success is evaluated against the target's live position. Therefore, T2 SPL serves as a proxy for path efficiency rather than a measure of time-optimal interception.

\subsection{Shared Planner and Execution Profiles}
\label{suppl:executor}
\paragraph{Planner-agnostic execution interface.} UAV-ON 2.0 separates high-level navigation decisions from low-level trajectory planning and flight control through a modular execution interface. At each decision point, the agent receives permitted onboard observations and vehicle state, and outputs an ordered set of candidate waypoints or a stop decision. The evaluation stack selects and bounds the waypoint command before passing it to the shared execution backend, limiting horizontal displacement to 5\,m and vertical displacement to $\pm2$\,m relative to the current vehicle position. The backend then generates and executes a feasible trajectory, while the agent remains responsible for semantic search, waypoint selection, and stopping decisions. This interface does not prescribe a particular local planning algorithm, although all baseline experiments reported in this paper use the same planner implementation and sensor configuration.

\paragraph{Current local planner implementation.} The evaluated backend adopts an EGO-Planner-style, ESDF-free trajectory-optimization pipeline implemented independently rather than wrapping the upstream EGO-Planner release. Each bounded waypoint is executed in three stages. \emph{(i) Guide-path generation}: weighted 3-D A$^*$ search over the incrementally constructed voxel map, with lateral and vertical detour candidates when the direct route is obstructed. \emph{(ii) Trajectory optimization}: cubic B-spline control points are optimized under smoothness, guide-attraction, and obstacle-distance objectives, without constructing a Euclidean distance field. \emph{(iii) Time allocation and tracking}: iterative time rescaling under the 2.0\,m/s speed and 2.0\,m/s$^2$ acceleration caps, with the trajectory tracked at 20\,Hz using velocity commands. Thus, waypoint execution relies on continuous trajectory tracking rather than simulator-level point-to-point motion primitives.

\paragraph{Online mapping and execution safety.} The planner constructs its local obstacle map exclusively from the five onboard depth cameras and vehicle state; ground-truth occupancy, scene meshes, object identities, and target poses are never provided. The map is reset at the beginning of each execution leg, active trajectories are revalidated against map updates, and clearance gates halt the vehicle before map-confirmed obstacles.
If trajectory optimization fails or a waypoint remains blocked, the vehicle hovers and retries planning using updated map observations. Persistent blockage produces a leg-level failure, which consumes one decision step and returns control to the agent from the achieved vehicle pose. No direct straight-line motion fallback is used. Collision immediately terminates the episode, whereas an agent-initiated stop is executed through trajectory cancellation and physical braking followed by a zero-velocity hold, rather than instantaneous simulator freezing.

\paragraph{Evaluated waypoint-level profile.} All four baseline agents in this study use the default waypoint-level execution profile with a maximum of $H=150$ high-level decisions. At each decision point, the agent issues waypoint candidates or a stop command, and the shared backend executes the selected bounded waypoint before the next decision. A failed execution leg also consumes a decision step, without necessarily terminating the episode. This profile provides a common execution and control interface for comparing high-level search and stopping behaviors under identical local planning constraints.

\paragraph{Proposed continuous-execution profile.} The modular interface also admits a proposed asynchronous execution profile for navigation policies that continuously update their motion commands. In this profile, the agent may issue a new waypoint or stop command during an active trajectory; the new command supersedes the current execution leg through the same interruption and braking mechanisms. The waypoint displacement bounds, collision semantics, and success criterion remain unchanged. Because high-frequency command streams do not correspond naturally to discrete decision steps, we propose replacing the step budget with a distance budget defined over the cumulative executed 3-D vehicle trajectory. A nominal budget of $B_{\mathrm{dist}}=800$\,m is selected to approximate the commanded-distance scale of the default profile: 150 decisions with maximum horizontal and vertical waypoint displacements of 5\,m and 2\,m correspond to an upper bound of approximately $150\sqrt{5^2+2^2}\approx808$\,m in cumulative waypoint-to-waypoint straight-line distance. Unlike the command-based reference, the budget counts actual traveled 3-D distance: hovering and planning contribute nothing, while all physical displacement (including avoidance and recovery motion) accumulates. Reaching the budget triggers controlled braking and budget-exhaustion termination; a separate episode-time limit prevents indefinite stalling.
The 800\,m budget is therefore a nominal scale alignment rather than a strict equivalence to the 150-step protocol, particularly in cluttered environments where detours increase traveled distance.
This continuous profile is proposed as an extension and is not used in the baseline experiments reported in this paper.

\subsection{Evaluation Fairness and Instrument Isolation}
\paragraph{Ground-truth isolation.} In addition to permitted onboard observations and vehicle state, each agent receives only sanitized episode metadata, including the episode identifier, scene, natural-language goal description, task condition, and initial vehicle pose. Target coordinates, ground-truth actor identifiers, reference paths, and privileged scene information are never exposed through agent-facing interfaces. Ground-truth target poses and distances are accessible only to evaluation-side components for metric computation. Recorded initial orientations were additionally audited for directional bias relative to target bearing (circular concentration $R=0.054$, suggesting limited directional concentration in the audited sample). All evaluated agents use the same local planning backend and waypoint constraints, ensuring that comparisons are conducted under a common execution implementation.

\paragraph{Evaluation instrument isolation.} Evaluation-side instrumentation operates independently of the navigation agents and shared planner, without feeding ground-truth information back into their decision or control processes. The dense oracle --- the goal-region-entry measurement described in the main paper --- samples UAV--target distances at 10\,Hz of simulation time along the executed trajectory, through a connection separate from all agents. Agents interface with the harness in one of two modes: some receive harness-sampled observations without any direct simulator access, while others sample observations themselves through a restricted read-only sensing interface. Both modes prohibit access to privileged target information, and evaluation records are kept separate from agent-facing data.

\section{Agent Implementations and Calibration}
\label{suppl:agents}

\subsection{Baseline Overview and Shared Components}
\begin{wraptable}{r}{0.6\textwidth}
\centering
\footnotesize
\setlength{\tabcolsep}{2.5pt}
\begin{tabular}{@{}p{1.55cm}p{2.0cm}p{1.9cm}p{2.2cm}@{}}
\toprule
Agent & Perception (frozen) & Exploration & Stopping rule \\
\midrule
Blind Random & --- (pose only) & random walk & $p{=}1/150$ per decision \\
CLIP-H~\cite{clip} & CLIP ViT-B/16 & greedy view selection & best-view cosine $\ge$ 0.24 \\
GDN-Frontier~\cite{groundingdino} & Grounding DINO (full) & shared frontier scaffold & same-cam conf $\ge$ 0.75, 2 hops \\
Qwen-Frontier~\cite{qwen3vl} & Qwen3-VL-8B & shared frontier scaffold & ITM raw $\ge$ 80, 2 hops \\
\bottomrule
\end{tabular}
\caption{\textbf{Agent summary}. All perception-model parameters are frozen; no navigation-policy training, trajectory supervision, or model fine-tuning on UAV-ON 2.0 was performed. The frontier agents' stopping thresholds were tuned on small development pilots (below). GDN- and Qwen-Frontier share the frontier scaffold but differ in \emph{both} the value-map scorer and the stopping rule.}
\label{suppl:agentstable}
\end{wraptable}
Table~\ref{suppl:agentstable} summarizes the four agents. All agents share the \emph{available} sensor interface (five RGB-D views plus ego state), the waypoint bounds, and the execution backend (Sec.~\ref{suppl:executor}), while their actual inputs differ: Blind Random uses only its own pose, CLIP-H scores four views, and the two frontier agents use all five cameras. GDN- and Qwen-Frontier run an identical FUEL-style frontier scaffold: each decision fuses the RGB-D views into a point cloud, voxelizes it into an occupancy grid, extracts 3D frontiers, paints a persistent 3D \emph{value map} with the agent's scorer (detection confidence or image--text similarity), and selects the highest-value frontier centroid as the next waypoint. This exploration map is the agent's own perceptual construct and is distinct from the executor's obstacle map (Sec.~\ref{suppl:executor}). The two frontier agents differ in the scorer that paints the value map and in the stopping rule.

\subsection{Agent-Specific Implementations}
\paragraph{Blind Random.}
Reads only its own pose; no RGB-D or semantic perception. Each decision draws a random azimuth with a 10--25\,m movement intent and $\pm 1.5$\,m vertical jitter, truncated by the shared 5\,m guard. Stopping is an independent per-decision Bernoulli draw with probability $1/150$ --- an expected stopping time of 150 decisions absent other terminations --- giving a deliberately non-semantic lower bound.

\paragraph{CLIP-H.}
Frozen CLIP ViT-B/16 (\texttt{openai/}\allowbreak\texttt{clip-vit-base-}\allowbreak\texttt{patch16}). The prompt is the full task text (``$a$ $<$name$>$. $<$description$>$'', 77-token truncation). Each decision scores the four fixed egocentric views --- front, left, right, and the downward camera --- by image--text cosine and flies a bounded step along the best-scoring direction. The agent maintains no spatial map or semantic memory, retaining only limited execution state for its motion guards. Stopping fires when the best view's cosine reaches 0.24, checked both before and after guard substitutions. Three guards are active in the released configuration: reverse-direction masking (a left$\leftrightarrow$right flip falls back to the second-best view), a ground-contact veto (descend is rejected when the downward depth reads $\le$5\,m), and a descent limiter (a check that vetoes further descent when the downward ground distance \emph{rises} while descending --- the vehicle is already below the surface --- plus a 15\,m monotone descent budget relative to spawn height).

\paragraph{GDN-Frontier.}
Frozen Grounding DINO (full checkpoint) runs in a separate GPU process and scores all five cameras each decision. The detection prompt is a short class phrase (``$a$ $<$name$>$'') extracted from the task text, augmented with at most one variant phrase mined from the task's own description via a fixed noun/color wordlist; detections under either phrase count, and no external retrieval or knowledge base is used at inference time. Frontier selection follows the shared scaffold: the value map is painted with maximum detection confidence, the highest-value frontier centroid becomes the next waypoint after a 3.5\,m near-field clearance re-ranking, and when any camera's confidence reaches 0.75 the waypoint instead steps along the detecting camera's azimuth (pursuit). Stopping requires confidence $\ge$0.75 on the \emph{same} camera in two consecutive decisions.

\paragraph{Qwen-Frontier.}
Frozen Qwen3-VL-8B-Instruct is served behind an OpenAI-compatible endpoint on a separate GPU (temperature 0). The image--text matching (ITM) prompt is the description sentence with the class name stripped (in our probe configuration, retaining the class name produced raw scores of 0 on chair-shadow views where the stripped prompt scored 30); all five cameras are scored each decision. The model is prompted for a 0--100 integer, affined to $[0.20, 0.95]$ --- a heuristic rescaling that paints the shared value map and ranks frontiers, not a calibrated probability. Pursuit steps along the hottest camera's azimuth when any camera reaches raw 60 (a downward hotspot yields a shallow descent); stopping requires the per-decision maximum raw score $\ge$80 in two consecutive decisions.

\subsection{Stopping Calibration and Diagnostics}
CLIP-H's 0.24 is transferred unchanged from UAV-ON~\cite{uavon}; the two frontier thresholds were selected on small development pilot runs and placed against the probe evidence below.
\textbf{CLIP-H.} A 591-view probe on train-side scenes (stratified azimuths, radii, and heights) measured near-ring ($\le$20\,m) best-view cosine medians of 0.199 versus 0.197 in the far field ($>$55\,m), with trigger rates near 1:1 at every threshold. Within this probe the similarity signal does not separate near from far --- consistent with the very low released SR (0.45\%), though not a proof that no threshold could work.
\textbf{GDN-Frontier.} Development probes show detector confidence on true targets overlapping distractor confidence (0.23--0.74 vs.\ 0.25--0.74) on stylized renders. The 0.75 threshold sits above the range observed in these probes --- a deliberately conservative choice --- and the two-hop same-camera confirmation further suppresses isolated false positives; the rule does not establish reliable target/distractor separation.
\textbf{Qwen-Frontier.} Aimed probes on large targets measured raw scores of 95 at $\le$20\,m, 85 at 25\,m, and 0 at 30\,m; the threshold 80 was set below the 25\,m level, so it cannot strictly separate the inside of the 20\,m success region from its outside (25\,m probes still score 85). In the same probes, small-target scores stayed at the scoring floor (ambient raw $\le$30 on urban scenes) across distances --- a property of the scoring signal under this probe configuration, not a general capability bound of the model.
\textbf{Threshold sensitivity.} Replaying logged scores across thresholds confirms that the signals, not their thresholds, bound these agents: CLIP-H's virtual SR stays $\le$0.8\% at \emph{any} threshold (126-episode replay; stops would trigger at median hop 4, 57\,m out), and Qwen-Frontier's raw thresholds 40--90 replay to zero stops (all decision hops remain $>$20\,m from the target, at floor scores).

\subsection{Implementation and Compute Cost}
\label{suppl:computecost}
The effective sensor configuration shared by all agents (five RGB-D views, runtime-read camera field of view (FOV), and depth-modality handling) is documented in Sec.~\ref{suppl:engineering}.
All released results were produced on a single $8\times$L40S node (48\,GB per card) in a stable configuration of seven simulator instances with four drones each --- 28 concurrent episodes --- the eighth card hosting model services; the vision--language model (VLM) service's memory footprint bounds the configuration at seven lanes. A full 2{,}000-episode pass costs ${\sim}7$ days of wall-clock for CLIP-H, ${\sim}4$ for Qwen-Frontier, ${\sim}2.5$ for GDN-Frontier, and ${\sim}1.5$ for Blind Random. Wall-clock reflects the joint effect of inference latency, episode duration, and termination behavior rather than model cost alone: CLIP-H has relatively low per-decision inference cost but frequently exhausts the full 150-step budget, resulting in the longest overall evaluation time, whereas Qwen-Frontier's per-decision VLM calls dominate its cost. A complete four-agent evaluation on a single node therefore takes about two weeks, which motivates the frozen nested subsets (Sec.~\ref{suppl:subsets}).

\section{Platform and Determinism Diagnostics}
\label{suppl:platform}

\subsection{Sensor Configuration}
\label{suppl:engineering}
Each UAV is equipped with five RGB-D cameras: four horizontal views at yaw angles of $0^\circ$, $90^\circ$, $-90^\circ$, and $180^\circ$, providing near-complete surrounding coverage, and one downward-facing camera. Depth observations are captured at $256\times256$ resolution. The effective camera FOV is approximately $89.9^\circ$, obtained from the simulator's camera-information interface at initialization and used consistently throughout the evaluation stack. Depth is consumed in meters, with scene-specific modality selection and runtime calibration where the primary depth output is non-metric; all effective configurations ship with the released evaluation stack.

\subsection{Observation Throughput}
Under multi-vehicle rendering load, the effective acquisition rate of full-resolution, five-camera observation batches is approximately $0.5$\,Hz --- the platform-level constraint behind the decision-point observation interface used by the evaluated agents. A reduced-resolution $360^\circ$ observation stream (the streaming interface's low-resolution mode, Sec.~\ref{suppl:platform}) achieves measured rates of $0.85$, $1.02$, and $1.26$\,Hz under nominal request frequencies of $1$, $2$, and $5$\,Hz, respectively; all figures are measured throughput, not requested rates. The navigation observation stream is independent of the evaluation-side instrumentation (Sec.~\ref{suppl:agents}), and its effective rate depends on the rendering workload and sensor configuration.

\subsection{OracleFast: Stopping-Time Diagnostics}
A controlled experiment examining when a reactive agent should stop: across 62 matched dynamic-target episodes, two stopping strategies run under otherwise identical conditions, both stopping on an idealized geometric oracle detector (field-of-view and distance based, ignoring occlusion) so that stopping timing is isolated from detection quality --- stop mid-leg the moment the target crosses the distance threshold, versus evaluating the same condition only at decision points. Decision-time stopping outperformed flight-time stopping (19\% vs.\ 6\% SR): braking during active flight overshoots the trigger distance (mean $+2.7$\,m, up to $11$\,m), pushing marginal triggers outside the success region, so more frequent stop evaluation does not improve success once physical braking is considered. OracleFast is a controlled execution diagnostic rather than a benchmark navigation agent.

\subsection{Reset Reproducibility}
The simulator employs a verified reset procedure consisting of repeated teleportation and initialization checks. The maximum spawn-position deviation observed across reset probes was $10.5$\,mm. An additional audit re-initialized the episodes of the frozen split twice: initial horizontal positions and yaw angles reproduced identically, with a handful of exceptions attributed to archived environment defects rather than initialization nondeterminism, and altitude reproducing at the millimeter-to-centimeter level, with the largest offsets occurring on the first episode of a freshly started scene process. These results demonstrate reproducibility of episode initialization, rather than deterministic reproduction of complete navigation trajectories.

\subsection{Streaming Decision Interface}
The platform additionally provides an asynchronous observation and decision interface for reactive navigation methods. Observations can be delivered during decision, flight, and hold phases. In-flight observations follow a latest-wins policy, while command arbitration uses execution-leg and sequence identifiers to prevent stale responses from overriding newer commands. Agents may update waypoints or request stopping during an active trajectory through the shared execution backend. Although the interface supports nominal sensing requests over a range of frequencies, the effective observation rate remains limited by the measured rendering and acquisition throughput described above. The dense oracle operates on the evaluation side and never exposes privileged target information to navigation agents or the planner. The proposed distance-budgeted continuous-execution profile, including its nominal $800$\,m trajectory-length budget, is described in Sec.~\ref{suppl:executor}; it is not used by the four evaluated baseline agents.

\section{Full and Extended Results}
\label{suppl:results}

\subsection{Extended Metrics and Paired Comparisons}
\label{suppl:pairedanalysis}
\paragraph{Exploration beyond the initial sampling range.}
UAV-ON~\cite{uavon} guarded its teleport-style actions with a method-side $\pm$50\,m confinement box; UAV-ON 2.0 sets no termination or failure rule tied to the initial sampling range, and Table~\ref{suppl:excursion} quantifies the resulting behavior. Qwen-Frontier is the only agent that ranges far horizontally: 59\% of its episodes at some point exceed the nominal 80\,m scale (median maximum excursion 95\,m; extreme 576\,m), while the other three stay mostly within it (17--29\% of episodes; medians 60--68\,m). CLIP-H's large final distances reflect vertical descent rather than horizontal ranging: its horizontal excursion median is 65\,m, yet its descent-heavy trajectories end far from the target plane. Excursion does not imply failure: 8 of the 212 successful episodes exceeded the 80\,m scale at some point and succeeded --- 7 of Qwen-Frontier's 65 successes and 1 of Blind Random's, every one verified to finish back inside the 80\,m reference --- so out-and-back search is a real, occasionally successful behavior under the unconfined protocol.

\begin{table}[t]
\centering
\footnotesize
\setlength{\tabcolsep}{4pt}
\begin{tabular}{@{}lrrrrr@{}}
\toprule
\multirow{2}{*}{Agent} & \multicolumn{3}{c}{Max.\ horiz.\ excursion (m)} & $>$80\,m & Succ.\ after \\
\cmidrule(lr){2-4}
 & Med. & P90 & Max & episodes & $>$80\,m \\
\midrule
Blind Random & 68 & 100 & 184 & 586/2{,}000 & 1/44 \\
CLIP-H & 65 & 100 & 353 & 489/2{,}000 & 0/9 \\
GDN-Frontier & 60 & 90 & 284 & 344/2{,}000 & 0/94 \\
Qwen-Frontier & 95 & 235 & 576 & 1182/2{,}000 & 7/65 \\
\bottomrule
\end{tabular}
\caption{\textbf{Exploration beyond the initial sampling range.} Decision-sampled maximum horizontal excursion from a fixed reference center (the static target center for T0/T1; the static patrol anchor for T2 --- live actor poses are never used), over each episode's per-action poses including the final one. The 80\,m scale is the nominal initialization range, not a flight boundary. ``Succ.\ after $>$80\,m'' counts successful episodes whose excursion exceeded it ($N$ = the agent's total successes, matching Table~\ref{tab:main}); all such episodes finish back inside the 80\,m reference.}
\label{suppl:excursion}
\end{table}

\begin{table}[t]
\centering
\footnotesize
\setlength{\tabcolsep}{5pt}
\begin{tabular}{@{}lrrrrrr@{}}
\toprule
\multirow{2}{*}{Scene} & \multicolumn{4}{c}{Full split} & 1k & 500 \\
\cmidrule(lr){2-5}
 & T0 & T1 & T2 & $N$ & $N$ & $N$ \\
\midrule
AncientTown & 37 & 46 & 14 & 97 & 49 & 25 \\
Barnyard & 50 & 19 & 29 & 98 & 50 & 26 \\
BattleField & 47 & 59 & 24 & 130 & 64 & 31 \\
BrushifyRoad & 46 & 30 & 38 & 114 & 57 & 28 \\
BrushifyUrban & 39 & 37 & 30 & 106 & 52 & 26 \\
CabinLake & 47 & 61 & 34 & 142 & 70 & 34 \\
CityPark & 47 & 49 & 32 & 128 & 63 & 31 \\
CityStreet & 47 & 48 & 36 & 131 & 65 & 32 \\
DownTown & 21 & 7 & 15 & 43 & 23 & 12 \\
EastVillage & 49 & 45 & 25 & 119 & 58 & 29 \\
IndustrialCity & 47 & 40 & 31 & 118 & 58 & 28 \\
MiddleAgeVillage & 48 & 41 & 16 & 105 & 52 & 26 \\
NYC & 27 & 28 & 31 & 86 & 44 & 22 \\
Neighborhood & 39 & 22 & 16 & 77 & 39 & 20 \\
Slum & 35 & 36 & 31 & 102 & 51 & 26 \\
TankCleaningCenter & 50 & 60 & 30 & 140 & 70 & 34 \\
UrbanJapan & 8 & 9 & 8 & 25 & 13 & 7 \\
Venice & 27 & 35 & 16 & 78 & 40 & 20 \\
WesternTown & 46 & 19 & 30 & 95 & 48 & 25 \\
WinterTown & 43 & 9 & 14 & 66 & 34 & 18 \\
\midrule
Total & 800 & 700 & 500 & 2{,}000 & 1{,}000 & 500 \\
\bottomrule
\end{tabular}
\caption{\textbf{Per-scene composition of the full frozen split and the lightweight subsets.} Left: the full split's per-condition composition; right: total episode counts per scene in UAV-ON 2.0-1k and Ablation-500. Each halving step keeps half of every (scene, condition) cell, with rounding in favor of the thinnest scenes.}
\label{suppl:scenesubsets}
\end{table}

\begin{table}[t]
\centering
\small
\setlength{\tabcolsep}{7pt}
\resizebox{\textwidth}{!}{
\begin{tabular}{@{}l cc cc@{}}
\toprule
\multirow{2}{*}{Pair (A $-$ B)} & \multicolumn{2}{c}{SR} & \multicolumn{2}{c}{OSR} \\
\cmidrule(lr){2-3}\cmidrule(lr){4-5}
 & $\Delta$ [95\% CI] & $p_{\mathrm{Holm}}$ & $\Delta$ [95\% CI] & $p_{\mathrm{Holm}}$ \\
\midrule
Blind Random $-$ CLIP-H    & $+1.75$ $[1.10, 2.45]$   & $1.5{\times}10^{-6}$  & $+5.00$ $[3.60, 6.45]$     & $4.1{\times}10^{-11}$ \\
Blind Random $-$ GDN-Frontier  & $-2.50$ $[-3.60, -1.40]$  & $3.0{\times}10^{-5}$  & $-3.45$ $[-5.25, -1.70]$   & $1.5{\times}10^{-4}$ \\
Blind Random $-$ Qwen-Frontier & $-1.05$ $[-2.05, -0.05]$  & $0.0527^{\dagger}$    & $-8.85$ $[-10.90, -6.90]$  & $7.8{\times}10^{-17}$ \\
CLIP-H $-$ GDN-Frontier    & $-4.25$ $[-5.25, -3.30]$  & $3.3{\times}10^{-18}$ & $-8.45$ $[-10.05, -6.85]$  & $4.3{\times}10^{-24}$ \\
CLIP-H $-$ Qwen-Frontier   & $-2.80$ $[-3.65, -2.00]$  & $2.9{\times}10^{-11}$ & $-13.85$ $[-15.70, -12.00]$ & $2.7{\times}10^{-48}$ \\
GDN-Frontier $-$ Qwen-Frontier & $+1.45$ $[0.35, 2.55]$   & $0.0253$              & $-5.40$ $[-7.30, -3.40]$   & $1.4{\times}10^{-7}$ \\
\bottomrule
\end{tabular}
}
\caption{\textbf{Paired episode-level comparisons on the $2{,}000$ shared test episodes.} $\Delta$ = success-rate difference in percentage points (A $-$ B); 95\% confidence intervals (CIs) from episode-level paired percentile bootstrap ($10^{4}$ resamples, fixed seed); $p$ from exact McNemar tests, Holm-adjusted across the six pairs within each metric. $^{\dagger}$Not significant at $0.05$ (see text).}
\label{suppl:paired}
\end{table}

\begin{table}[t]
\centering
\footnotesize
\setlength{\tabcolsep}{7pt}
\begin{tabular}{@{}llccccc@{}}
\toprule
\multirow{2}{*}{Scene axis} & \multirow{2}{*}{Asset axis} & \multirow{2}{*}{Episodes} & \multicolumn{4}{c}{SR (\%)} \\
\cmidrule(lr){4-7}
 & & & Blind & CLIP-H & GDN & Qwen \\
\midrule
Shared families (15) & Seen assets & 506 & 1.98 (10) & 0.59 (3) & 5.53 (28) & 3.56 (18) \\
Shared families (15) & Unseen assets & 935 & 2.78 (26) & 0.43 (4) & 4.39 (41) & 2.57 (24) \\
Test-only families (5) & Seen assets & 218 & 0.92 (2) & 0.46 (1) & 7.34 (16) & 8.26 (18) \\
Test-only families (5) & Unseen assets & 341 & 1.76 (6) & 0.29 (1) & 2.64 (9) & 1.47 (5) \\
\bottomrule
\end{tabular}
\caption{\textbf{Generalization: joint scene $\times$ asset breakdown of the frozen evaluation split.} Scene axis: map families shared with the training split vs.\ test-only families (Barnyard, BattleField, BrushifyRoad, CityStreet, NYC). Asset axis: construction-time asset isolation (seen-in-training status). SR in percent with success counts in parentheses (Blind~$=$~Blind Random, GDN~$=$~GDN-Frontier, Qwen~$=$~Qwen-Frontier). The four cells partition the 2{,}000 episodes; each axis's marginal slices follow by summing cell pairs, and success counts sum across cells to the frozen totals of Table~\ref{tab:main}.}
\label{suppl:scenesplits}
\end{table}
Because all four agents ran the same $2{,}000$ episodes, their outcomes can be compared exactly per episode (Table~\ref{suppl:paired}). Five of the six SR pairs differ significantly after Holm correction, and all six OSR pairs do; the one borderline case is Blind Random vs.\ Qwen-Frontier, whose bootstrap interval marginally excludes zero while the exact McNemar test does not ($p=0.0527$). The most instructive comparison is the frontier pair: GDN-Frontier leads SR ($+1.45$\,pp, $p=0.0253$) while Qwen-Frontier leads OSR ($+5.40$\,pp, $p=1.4{\times}10^{-7}$) --- entering the goal region and completing the task are different skills, and the two metrics separate them. The agents' successes agree: only 16 episodes are solved by both frontier agents, against 78 solved only by GDN-Frontier and 49 only by Qwen-Frontier.
The frontier pair also starts even --- both solve 52 of the 800 open-visible episodes --- and separates only under occlusion and target motion. A map-family cluster bootstrap (the 20 families as resampling units) widens the intervals by roughly $1.5$--$2\times$ but leaves every verdict unchanged, the borderline pair included. Because GDN- and Qwen-Frontier differ in perception and stopping at the same time, their contrast compares two agent designs under shared execution rather than isolating a single component. These differences are measurable but modest: the best absolute SR is 4.70\%, so the ranking separates early-stage agents on a benchmark whose ceiling is still far away.

\subsection{Result Provenance}
\label{suppl:prov}
Each released pool contains exactly $2{,}000$ episodes per agent, scored exactly once under the frozen evaluation semantics; for every episode the record of the latest completed attempt is used, selected by completion timestamp rather than outcome. OSR and Safe OSR are evaluated over each episode's executed trajectory against the goal region (the live target pose for dynamic goals, including the final stop). All reported cells use the full frozen denominators ($n{=}2{,}000$; 800/700/500 per condition) with no exclusions; inter-drone contact is treated as an infrastructure anomaly rather than a navigation outcome, and the frozen release contains none. Episode identity is audited against the frozen registry on every analysis run (start pose, goal, task type, object, mover; 8{,}000/8{,}000 checks across the four agents).

\subsection{Lightweight Evaluation Subsets}
\label{suppl:subsets}
Running all four agents on the full split is the official protocol but deliberately heavyweight (Sec.~\ref{suppl:computecost}). For cheaper iteration and ablations we release two frozen, strictly nested subsets:
\begin{itemize}
\item \textbf{UAV-ON 2.0-1k} (\texttt{testset1k}): $1{,}000$ episodes (400/350/250 per condition) --- half of every (scene, condition) cell of the full split, with rounding in favor of the thinnest scenes.
\item \textbf{Ablation-500} (\texttt{testset\_abl500}): $500$ episodes (200/175/125) --- the same halving applied inside the 1k subset, so Ablation-500 $\subset$ UAV-ON 2.0-1k $\subset$ full split.
\end{itemize}
Selection is stratified by scene and condition only and is outcome-agnostic --- never based on any agent's results. Table~\ref{suppl:scenesubsets} gives the per-scene composition of all three pools. Table~\ref{suppl:subsettable} reports reference scores obtained by re-scoring the frozen full-pool records on the subset episodes (no new simulation; the same pipeline as Table~\ref{tab:main}), cutting the per-pass cost proportionally. At low success rates the estimates fluctuate with the draw --- GDN-Frontier's SR moves $4.70 \to 3.50 \to 2.60\%$ across full/1k/500 --- so the subsets serve development and ablation calibration; official comparisons use the full $2{,}000$-episode split.

\begin{table}[t]
\centering
\footnotesize
\resizebox{\textwidth}{!}{
\begin{tabular}{@{}llcccccc@{}}
\toprule
Agent & Subset & SR (\%) & OSR (\%) & Safe OSR (\%) & Collision (\%) & DTS (m) & SPL \\
\midrule
Blind Random & full 2{,}000 & 2.20 & 9.10 & 8.10 & 6.70 & 59.8 & 0.0028 \\
 & UAV-ON 2.0-1k & 1.90 & 8.90 & 7.60 & 6.80 & 60.2 & 0.0019 \\
 & Ablation-500 & 2.80 & 9.20 & 8.20 & 6.60 & 59.8 & 0.0028 \\
\addlinespace[1.5pt]
CLIP-H & full 2{,}000 & 0.45 & 4.10 & 4.10 & 2.25 & 115.0 & 0.0011 \\
 & UAV-ON 2.0-1k & 0.40 & 4.40 & 4.40 & 2.20 & 115.2 & 0.0015 \\
 & Ablation-500 & 0.40 & 4.60 & 4.60 & 2.00 & 114.3 & 0.0015 \\
\addlinespace[1.5pt]
GDN-Frontier & full 2{,}000 & 4.70 & 12.55 & 12.15 & 5.10 & 56.7 & 0.0239 \\
 & UAV-ON 2.0-1k & 3.50 & 11.40 & 11.10 & 5.30 & 57.0 & 0.0172 \\
 & Ablation-500 & 2.60 & 12.00 & 11.60 & 5.40 & 57.5 & 0.0117 \\
\addlinespace[1.5pt]
Qwen-Frontier & full 2{,}000 & 3.25 & 17.95 & 17.10 & 7.35 & 103.3 & 0.0152 \\
 & UAV-ON 2.0-1k & 3.30 & 17.20 & 16.50 & 7.40 & 104.2 & 0.0159 \\
 & Ablation-500 & 2.40 & 14.40 & 14.00 & 7.60 & 105.2 & 0.0118 \\
\bottomrule
\end{tabular}
}
\caption{\textbf{Lightweight subsets: reference scores.} Subset episode sets are seeded stratified halves (nested; Sec.~\ref{suppl:subsets}); scores re-score the frozen full-pool records through the identical pipeline as Table~\ref{tab:main}. DTS $=$ mean final agent--target distance at termination. No new simulation is involved. The subsets are intended for development iteration and ablations; official comparisons use the full $2{,}000$-episode split.}
\label{suppl:subsettable}
\end{table}

\subsection{Scene and Object Generalization}
\label{suppl:scenegen}
\label{suppl:objgen}
Table~\ref{suppl:scenesplits} breaks the frozen results along the two generalization axes; per-scene composition is in Table~\ref{suppl:scenesubsets}. The \emph{scene axis} contrasts the 15 map families shared with the training split (1{,}441 episodes) with the five test-only families (559). The \emph{object axis} uses the seen-in-training flag --- a construction-time annotation of whether the target's asset was also placed in the training scenes, fixed at construction and never re-derived from episode overlap or category co-occurrence; test-side unseen rates are 50.4\%/64.4\%/84.4\% for T0/T1/T2.
Summing cells recovers each axis's marginal slices and reproduces the main paper's statements: neither frontier agent drops consistently on test-only families, while both drop on unseen assets. The unseen-asset penalty holds within both scene strata --- GDN-Frontier falls from 5.53\% to 4.39\% on shared families and from 7.34\% to 2.64\% on test-only; Qwen-Frontier from 3.56\% to 2.57\% and from 8.26\% to 1.47\% --- while Blind Random shows no gradient on either axis. The strongest cell for both frontier agents is test-only scenes with seen assets. These are descriptive comparisons: per-cell success counts are small (1--41) and the two axes are not independently controlled, so we read them as qualitative trends rather than effects of scene or asset novelty alone. Success counts sum across cells to the frozen totals of Table~\ref{tab:main}.

\subsection{SPL and Path-Efficiency Analysis}
The per-episode SPL term is $g_i / \max(g_i, \ell_i)$ --- goal-region geodesic over own path length, capped at 1 --- multiplied by the success indicator. Failed episodes contribute 0 \emph{by definition}, so the path term is carried only by successful episodes and the SPL denominator never depends on trajectory archives. Aggregate SPL therefore decomposes exactly: $\mathrm{SPL} = \mathrm{SR} \times \bar{r}$, with SR as a ratio and $\bar{r}$ the mean path efficiency of successful episodes. On the frozen split $\bar{r} = 0.508$ for GDN-Frontier versus $0.466$ for Qwen-Frontier --- GDN-Frontier's SPL lead comes from both a higher success rate and more efficient successful trajectories.

\section{Reproducibility and Release Information}
\label{suppl:repro}

\subsection{Running the benchmark}
A single entry point drives full campaigns end to end --- scene lifecycle, verified spawns, method subprocesses, termination, and metrics --- with a multi-instance orchestrator for parallel scheduling; every reported metric is recomputable from archived run artifacts alone. Environment: packaged Unreal Engine (UE) 4.27 scenes with AirSim, and a Python environment with pinned dependencies.

\subsection{Reproducibility statement}
The release bundles the complete evaluation framework --- scene lifecycle, verified spawning, the shared execution backend, metrics, and the four reference agent implementations --- together with the packaged scene binaries and the frozen dataset: the $2{,}000$-episode test split with its goal-region registry and the nested lightweight subsets. The release is registry-locked: all $2{,}000$ goal-region reference entries are valid, and any post-release change would ship as a new version with a diff manifest. All agent configurations and stopping thresholds are specified in Sec.~\ref{suppl:agents}, executor parameters in Sec.~\ref{suppl:executor}, and compute cost in Sec.~\ref{suppl:computecost}; statistical methodology is documented in Sec.~\ref{suppl:pairedanalysis}.

\subsection{Sim-to-real positioning}
The waypoint contract is the sim-side carrier of a backend-swappable execution interface; the paper claims no real-world transfer. The streaming decision interface (Sec.~\ref{suppl:platform}) is the platform affordance for future sim-to-real method development.

\end{document}